\pdfoutput=1
\documentclass[10pt,twocolumn,letterpaper]{article}
\usepackage[T1]{fontenc}
\usepackage[pagenumbers]{cvpr}
\usepackage{amsmath,amssymb}
\usepackage{booktabs}
\usepackage{array}
\usepackage{multirow}
\usepackage{microtype}
\usepackage{xspace}
\newcommand{\bench}{REGARD\xspace}
\newcommand{\benchfull}{Referring and Grounding Across Rich-text Domains\xspace}

\newcommand{\notapplicable}{\textemdash}
\newcolumntype{L}[1]{>{\raggedright\arraybackslash}p{#1}}
\newcolumntype{C}[1]{>{\centering\arraybackslash}p{#1}}

\definecolor{cvprblue}{rgb}{0.21,0.49,0.74}
\definecolor{promptbg}{HTML}{F8FAFC}
\definecolor{promptbd}{HTML}{CBD5E1}
\definecolor{prompthead}{HTML}{EBF3FB}

\newcommand{\promptbox}[3]{%
  \noindent\setlength{\fboxsep}{0pt}\setlength{\fboxrule}{0.65pt}%
  \fcolorbox{promptbd}{promptbg}{%
    \begin{minipage}{\dimexpr\linewidth-1.3pt\relax}%
      \colorbox{prompthead}{%
        \parbox{\dimexpr\linewidth-12pt\relax}{\rule{0pt}{9.5pt}\scriptsize\textbf{\textcolor{cvprblue}{#1}}\enspace\hfill{\scriptsize\textcolor{black!65}{#2}}\rule[-4pt]{0pt}{4pt}}%
      }\par\nointerlineskip%
      \textcolor{promptbd}{\hrule height 0.55pt}%
      \par\smallskip%
      \hspace*{6pt}\begin{minipage}{\dimexpr\linewidth-12pt\relax}%
        \scriptsize\ttfamily\frenchspacing\raggedright #3%
      \end{minipage}\par\smallskip%
    \end{minipage}%
  }%
}

\usepackage[breaklinks,colorlinks,allcolors=cvprblue]{hyperref}

\title{\bench: Multi-Target Grounding and Relational Referring in Text-Rich Images}

\author{
Yunxiang Zhang \quad Zongyi Li \quad Yan Hong \quad Jun Lan$^{\dagger}$ \quad Huijia Zhu \quad Weiqiang Wang \\
Ant Group \\
{\tt\footnotesize \{zhangyunxiang.zyx, lizongyi.lzy, ruoning.hy, yelan.lj, huijia.zhj, weiqiang.wwq\}@antgroup.com}
}

\begin{document}
\twocolumn[{
\renewcommand\twocolumn[1][]{#1}
\maketitle
\vspace{-18pt}
\begin{center}
\includegraphics[width=0.92\textwidth]{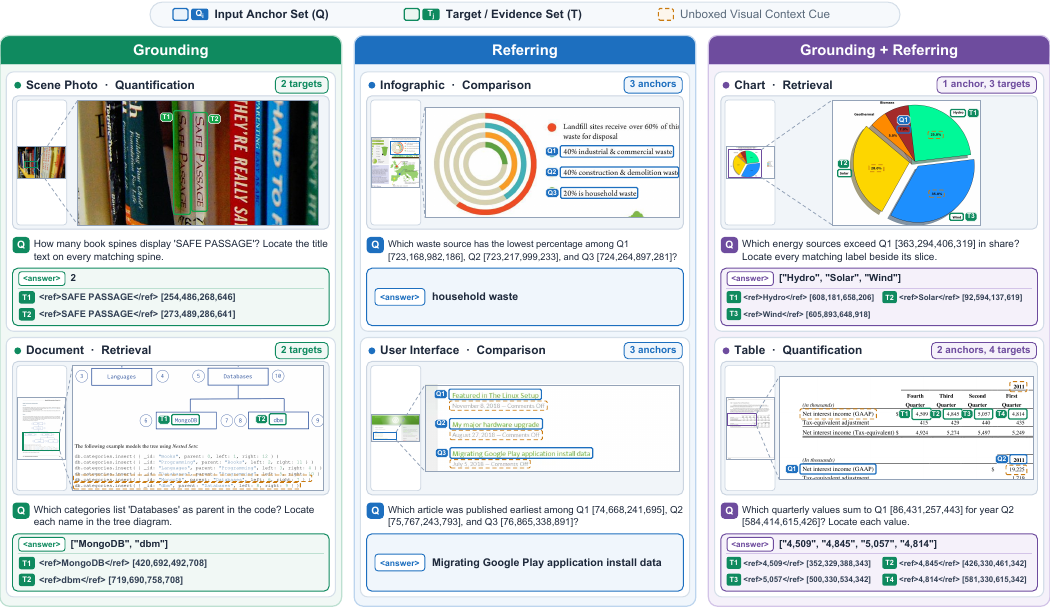}
\captionsetup{hypcap=false}
\captionof{figure}{\textbf{Overview of \bench across six text-rich visual domains.} Examples illustrate grounding complete target sets, reasoning across multiple referenced regions in layout context, and combining both across digital graphics and natural scenes.}
\label{fig:interactions}
\end{center}
\vspace{-12pt}
}]

{\renewcommand{\thefootnote}{}\footnotetext{$^{\dagger}$Corresponding author.}}

\begin{abstract}
Modern vision-language models (VLMs) can read dense pages and answer holistic questions, yet often falter when grounding answers to exact spatial evidence or reasoning over user-specified regions. Meanwhile, existing benchmarks largely evaluate single-span localization or isolated box reading on clean digital pages, overlooking real-world queries requiring \emph{grounding complete target sets}, \emph{visual reasoning across multiple referenced regions}, or handling \emph{distorted scene text in the wild}. To bridge this gap, we build a scalable multi-region visual-text data engine that decouples visual-spatial query synthesis from coordinate regression via symbolic region indexing and dual-stage verification, constructing a large-scale (${\sim}96\mathrm{K}$) training corpus and \textbf{\bench}, a human-curated benchmark spanning documents, tables, charts, infographics, user interfaces, and natural scene photographs. Across text grounding, region referring, and region-conditioned grounding tasks, \bench evaluates multi-target retrieval, region understanding, cross-region visual association, comparison, quantification, and verification. Benchmarking frontier proprietary and open-weight VLMs on \bench reveals that even models with strong holistic visual question answering (VQA) accuracy struggle with complete multi-target grounding, multi-region reasoning, and distorted scene text. We further propose a two-stage post-training framework coupling crop-privileged on-policy self-distillation (OPSD) with set-aware multi-task group-relative policy optimization (GRPO), substantially advancing multi-target grounding and referring on \bench while transferring effectively to external benchmarks.
\end{abstract}

\section{Introduction}
\label{sec:introduction}

Text-rich visual environments---from dense digital layouts to everyday street scenes---encode rich semantic and spatial structure central to human--AI interaction. While modern vision-language models (VLMs)~\cite{anthropic2026claude5,openai2026gpt6,google2026gemini38,bai2025qwen3vl} achieve strong results on holistic page reading and visual question answering (VQA), interactive visual understanding demands finer spatial precision: models must accurately \emph{ground} queries to relevant text regions and \emph{refer} to user-designated regions during visual reasoning (Figure~\ref{fig:interactions}).

Although recent studies have extended VLMs beyond plain QA toward text--box localization~\cite{hu-etal-2024-mplug,xu2026qmask}, evidence attribution~\cite{li2025trig,zhu2024mmdocbench,venna2026m3grounder}, and document grounding and referring~\cite{zhou2025dogr}, existing benchmarks remain constrained along both \emph{interaction complexity} and \emph{visual scope}. On the interaction side, prior evaluations largely focus on locating a single target span or recognizing text inside an isolated box. In realistic workflows, however, a single query often matches \emph{multiple target instances} distributed across a layout, while user-selected regions rarely stand in isolation---answering typically requires \emph{visual reasoning across multiple referenced regions} within surrounding layout or scene context. On the visual side, current benchmarks focus predominantly on clean, planar digital pages, rarely coupling multi-target grounding and multi-region reasoning with real-world photographs where perspective distortion, cluttered backgrounds, and irregular signage compound perceptual and spatial ambiguity.

Scaling multi-region grounding and referring across structured layouts and natural scenes is non-trivial: prompting VLMs to directly emit coordinates often produces imprecise boxes and incomplete target sets, whereas manual multi-box annotation is costly to scale. We address this challenge with a multi-region visual-text data engine (Figure~\ref{fig:pipeline}) that decouples visual-spatial query synthesis from raw coordinate regression through symbolic region indexing, role-aware generation, and dual-stage verification. Using this engine, we construct a large-scale (${\sim}96\mathrm{K}$) training corpus alongside \textbf{\bench} (\emph{\benchfull}), a human-curated benchmark across six domains: documents, tables, charts, infographics, user interfaces, and natural scene photographs. Pairing structured digital graphics with geometrically distorted scene text in the wild, \bench systematically evaluates multi-target retrieval, region understanding, and cross-region visual association, comparison, quantification, and verification across grounding, referring, and combined tasks.

Benchmarking frontier proprietary and open-weight VLMs on \bench exposes two pronounced bottlenecks: models frequently misread dense or distorted regions when conditioned on raw coordinate prompts, and even when predicting the correct answer, they often recover only partial target sets or misbind text to boxes. Directly targeting these two failure modes on our synthesized training corpus, we propose a \emph{privilege-to-policy post-training framework} (Figure~\ref{fig:baseline}). Stage~1 introduces crop-privileged regional on-policy self-distillation (OPSD)~\cite{zhao2026opsd}, internalizing fine-grained reading from zoomed-in anchor crops into single-pass full-image inference over high-discrepancy tokens. Stage~2 performs set-aware multi-task group-relative policy optimization (GRPO)~\cite{shao2024deepseekmath} with continuous bipartite grounding and answer--evidence synergy rewards, substantially improving multi-target grounding and relational referring on \bench while generalizing directly to external benchmarks including DOGR-Bench~\cite{zhou2025dogr}, DocLocal4K~\cite{hu-etal-2024-mplug}, and OCRBench~v2~\cite{fu2025ocrbenchv2}.

Our main contributions are summarized as follows:
\begin{itemize}[leftmargin=*,nosep,topsep=3pt,itemsep=2pt]
\item We build a scalable multi-region visual-text data engine for text-rich grounding and referring, constructing a large-scale (${\sim}96\mathrm{K}$) training corpus together with high-precision evaluation data across structured layouts and natural scenes.
\item We present \bench, a human-curated benchmark across six graphic and scene domains---including distorted text in the wild---exposing key VLM bottlenecks in multi-target grounding and multi-region visual reasoning.
\item We propose a privilege-to-policy post-training framework coupling crop-privileged regional self-distillation with set-aware multi-task reinforcement learning, substantially improving performance on \bench with strong out-of-benchmark transfer.
\end{itemize}

\section{Related Work}
\label{sec:related}

\paragraph{Text-rich visual understanding and reasoning.}
Early visual-text benchmarks evaluate answer-only VQA over natural scene text~\cite{singh2019textvqa}, documents~\cite{mathew2021docvqa}, charts~\cite{masry2022chartqa}, and infographics~\cite{mathew2022infographicvqa}, alongside visual element grounding on graphical user interfaces~\cite{cheng2024seeclick}, motivating high-resolution visual-text architectures~\cite{hu-etal-2024-mplug,liu2024textmonkey}. Comprehensive suites such as OCRBench~v2~\cite{fu2025ocrbenchv2} and CC-OCR~\cite{yang2025ccocr} subsequently broadened evaluation across diverse perception, literacy, and standalone grounding subtasks. Rather than evaluating localization and visual reasoning in separate tracks, \bench integrates region referring and multi-target grounding directly into visual understanding across digital layouts and natural scenes.

\begin{table*}[t]
\centering\footnotesize
\caption{\textbf{Comparison with representative benchmarks for text-rich grounding, referring, and answer attribution.} Modes denote Grounding (G), Referring (R), and combined Grounding + Referring (GR).}
\label{tab:related}
\setlength{\tabcolsep}{3.95pt}
\begin{tabular}{llcc ll}
\toprule
Benchmark & Visual Domains & Scene Text & Modes & Referring Scope & Grounding Target Scope \\
\midrule
DocLocal4K~\cite{hu-etal-2024-mplug} & Doc, Table, Chart, Web, Scene & \checkmark & G, R & Single-box transcription & Single-span granular box \\
TABench~\cite{xu2026qmask} & Doc, Scene & \checkmark & G, R & Single-box transcription & Repeated-string lexical boxes \\
TRIG-Bench~\cite{li2025trig} & Doc, Chart, Info, Scene & \checkmark & G & \notapplicable & Answer-evidence boxes \\
MMDocBench~\cite{zhu2024mmdocbench} & Doc, Table, Chart, Info & -- & G, R & Single-box transcription & Supporting-evidence boxes \\
M3Grounder~\cite{venna2026m3grounder} & Doc, Table, Chart & -- & G & \notapplicable & Multigranular multi-span masks \\
DOGR-Bench~\cite{zhou2025dogr} & Doc, Chart, Poster & -- & G, R, GR & Primarily single-region QA & Grounded reasoning spans \\
\midrule
\textbf{\bench (Ours)} & \textbf{Doc, Table, Chart, Info, UI, Scene} & \textbf{\checkmark} & \textbf{G, R, GR} & \textbf{Multi-region visual reasoning} & \textbf{Complete multi-target sets} \\
\bottomrule
\end{tabular}
\end{table*}

\paragraph{Visual text grounding and answer attribution.}
Table~\ref{tab:related} compares \bench with representative benchmarks that evaluate spatial coordinates in text-rich images. Foundational spotting methods~\cite{liu2023sptsv2} and text--box localization benchmarks such as DocLocal4K~\cite{hu-etal-2024-mplug} and TABench~\cite{xu2026qmask} focus on word-, line-, or string-level alignment without broader relational reasoning. Evidence-attribution benchmarks---including TRIG~\cite{li2025trig}, MMDocBench~\cite{zhu2024mmdocbench}, and M3Grounder~\cite{venna2026m3grounder}---pair document QA with supporting boxes or multi-span masks (with MMDocBench additionally testing isolated single-box recognition), yet treat output localization as post-hoc attribution for unanchored queries rather than evaluating multi-anchor relational referring or complete multi-target recovery. DOGR~\cite{zhou2025dogr} incorporates grounding, referring, and combined tasks across PDF pages, charts, and posters, yet remains confined to clean planar graphics and primarily single-region queries. In contrast, \bench extends coverage to user interfaces and distorted scene text in the wild, while systematically evaluating complete multi-target sets and multi-region visual reasoning.

\paragraph{Spatial referring and region-conditioned visual reasoning.}
In natural images, spatial referring has progressed from single-object referring expressions~\cite{yu2016modeling} and point-conditioned VQA~\cite{mani2022pointask} to region-aware and primitive-grounding multimodal models~\cite{peng2024kosmos2,you2024ferret,yu2026groundingpi} and contextual multi-region reasoning in GAR-Bench~\cite{wang2026gar}. In text-rich images, however, prior region-conditioned settings largely remain at basic local perception---given a box prompt, models recognize, translate, or summarize enclosed text, as in region-focused reading~\cite{liu2024fox} or box-to-text subtasks~\cite{hu-etal-2024-mplug,zhu2024mmdocbench}, while Doc-CoB~\cite{mo2025doccob} uses intermediate boxes as a guidance chain for page QA. Moving beyond isolated readout, \bench requires jointly interpreting one or multiple referenced regions within surrounding layout or scene context.

\paragraph{Post-training for visual perception and spatial reasoning.}
To resolve fine-grained visual details, active search and visual-tool paradigms~\cite{wu2024vstar,zheng2026deepeyes} iteratively crop regions at test time, incurring multi-turn latency while fragmenting global layout context. Meanwhile, on-policy distillation~\cite{agarwal2024onpolicy,gu2024minillm,zhao2026opsd} aligns student trajectories without exposure bias, and verifiable reinforcement learning~\cite{shao2024deepseekmath} has been extended to visual detection and single-object grounding~\cite{liu2025visualrft,shen2025vlmr1}. Our framework bridges both directions without test-time cropping overhead, distilling crop-privileged anchor perception into single-pass inference before optimizing bipartite set-level rewards via multi-task GRPO.

\section{Multi-Region Visual-Text Data Engine}
\label{sec:engine}
\label{sec:annotation}

\begin{figure*}[t]
\centering
\includegraphics[width=\textwidth]{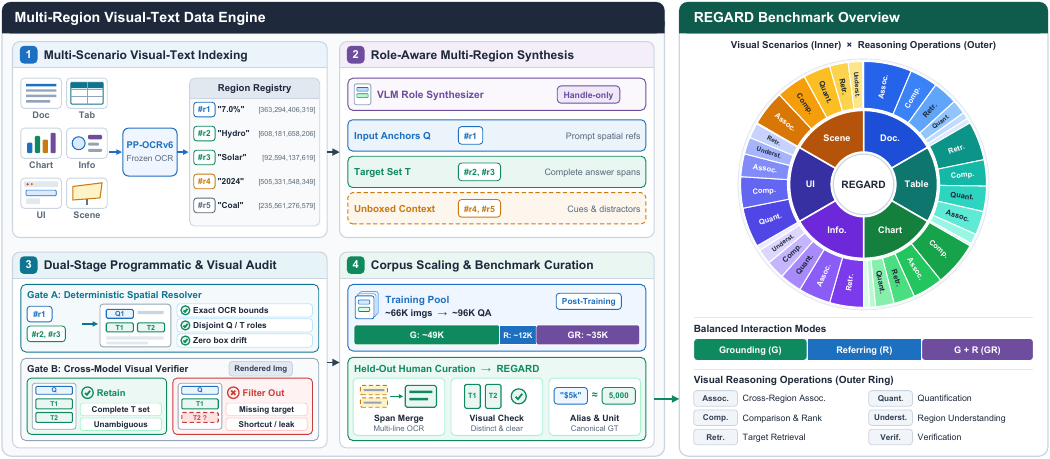}
\caption{\textbf{Overview of our multi-region visual-text data engine and \bench.} \emph{Left:} Four-stage pipeline covering PP-OCRv6 visual-text indexing, role-aware multi-region synthesis, dual-stage spatial and visual verification, and corpus scaling with held-out human curation. \emph{Right:} Distribution of \bench across visual domains, reasoning operations, and interaction modes.}
\label{fig:pipeline}
\end{figure*}

Constructing fine-grained grounding and referring data across diverse text-rich scenes faces a fundamental tension between \emph{spatial precision} and \emph{visual reasoning depth}. Manually annotating multi-box queries and complete target sets across dense layouts and cluttered street scenes is prohibitively labor-intensive. Conversely, our preliminary pilot explorations confirm that even frontier VLMs struggle to directly emit accurate multi-region coordinates on dense layouts and distorted scenes---frequently producing shifted or text-clipping boxes and collapsing into trivial single-region queries. To address these challenges, we develop an automated multi-region visual-text data engine (Figure~\ref{fig:pipeline}, left) that decouples visual-spatial query synthesis from coordinate regression via structured region indexing, role-aware generation, and dual-stage visual verification. By elevating spatial synthesis from raw coordinate prediction to structured region reasoning, our engine preserves detector-aligned box precision without generator coordinate drift and scales rich multi-target, cross-region supervision across domains.

\subsection{Multi-Domain Visual-Text Indexing}
\label{sec:indexing}
To cover both structured digital layouts and distorted scene text in the wild, we curate high-resolution source images from five public corpora spanning six visual domains: multi-column \emph{documents} and hierarchical \emph{tables} from DocLayNet~\cite{pfitzmann2022doclaynet}, quantitative \emph{charts} from ReachQA~\cite{he2025reachqa}, visually dense \emph{infographics} from InfographicVQA~\cite{mathew2022infographicvqa}, interactive \emph{user interfaces} from WebUI~\cite{wu2023webui}, and in-the-wild \emph{natural scene photographs} and physical signage from HierText~\cite{long2022towards}. Rather than passing unstructured text dumps into a generator, we parse each image with a frozen PP-OCRv6~\cite{zhang2026ppocrv6} detector--recognizer to construct a structured \emph{visual-text region registry}. Every detected text span is indexed by a unique symbolic handle paired with its recognized text and normalized bounding box, forming a unified spatial vocabulary across planar grids, nested UIs, and perspective-distorted street signage.

\subsection{Role-Aware Multi-Region Query Synthesis}
\label{sec:synthesis}
Conditioned jointly on the high-resolution image and its region registry, we employ Qwen3.5-397B~\cite{qwenteam2026qwen35} to synthesize diverse multi-region queries and grounded responses by referencing symbolic region handles rather than regressing raw coordinates. To prevent trivial single-box readout or leaked visual cues, our synthesis protocol enforces \emph{explicit spatial role partitioning}: each synthesized instance assigns task-relevant regions to three mutually exclusive roles---(i)~\emph{user-referenced regions} supplied as spatial context in the prompt, (ii)~\emph{target answer regions} to be localized in the response, and (iii)~\emph{unannotated contextual cues} (such as table headers, chart legends, axis ticks, or adjacent storefront signs) that visually mediate reasoning without being explicitly marked. The generator anchors questions in fine-grained visual attributes, layout structure, and cross-region spatial relations while incorporating visually confusable distractors (\eg, neighboring rows, similar chart slices, or repeated signage), enforcing genuine multi-region visual reasoning.

\subsection{Dual-Stage Verification and Dataset Construction}
\label{sec:verification}
Symbolic candidates ($99.0\%$ generation rate) pass through sequential programmatic and visual gates. First, a \emph{deterministic spatial resolver} materializes exact boxes and text from the registry while enforcing structural validity, coordinate bounds, and disjoint roles---passing $96.8\%$ of generated candidates and avoiding generator-side coordinate drift by construction. Second, an independent cross-model visual verifier (Kimi-K3~\cite{kimiteam2026kimik3}) audits each resolved sample on the rendered image to reject ambiguous referents, spatial shortcuts, incomplete target sets, or visual--answer mismatches, retaining $91.6\%$ ($87.8\%$ end-to-end yield; $87.0\%$ Gate~B retention on cluttered street scenes). Scaling this engine across nearly $66\mathrm{K}$ unique images yields a unified corpus of nearly $96\mathrm{K}$ verified instances spanning grounding (${\sim}49\mathrm{K}$), referring (${\sim}12\mathrm{K}$), and combined (${\sim}35\mathrm{K}$) tasks.

\section{The \bench Benchmark}
\label{sec:benchmark}

Complementing our large-scale training corpus, we curate \bench (\emph{\benchfull}) from held-out source imagery to evaluate VLMs on multi-target grounding and multi-region visual reasoning across structured graphics and real-world scenes (Figure~\ref{fig:pipeline}, right).

\subsection{Task Formulation and Visual Operations}
\label{sec:tasks}
Given an image $I$ and a natural-language query $q$, let $Q = \{b_i\}_{i=1}^{|Q|}$ denote optional user-designated reference boxes and $T = \{(s_j, b_j)\}_{j=1}^{|T|}$ denote grounded output text--box spans accompanying final answer $a$. \bench evaluates three interaction modes $m \in \{\mathrm{G}, \mathrm{R}, \mathrm{GR}\}$ (Figure~\ref{fig:interactions}): \textbf{Grounding (G)}, $(I, q) \mapsto (a, T)$, predicts $a$ and localizes the required target or supporting set $T$; \textbf{Referring (R)}, $(I, q, Q) \mapsto a$, answers $q$ over referenced anchors $Q$ within global visual context; and \textbf{Grounding + Referring (GR)}, $(I, q, Q) \mapsto (a, T)$, conditions on $Q$ to predict both $a$ and $T$.

Across these modes, \bench centers evaluation on \emph{multi-target sets} and \emph{cross-region visual reasoning}. Over half of G and GR queries ($55.9\%$) require localizing multiple target spans ($|T| \ge 2$), including a dedicated \emph{complete-set} subset demanding recovery of every qualifying visual instance in the image, while $53.7\%$ of R and GR queries condition on multiple reference anchors ($|Q| \ge 2$). Queries span six visual reasoning operations---\emph{target retrieval}, \emph{region understanding}, \emph{cross-region association}, \emph{comparison and ranking}, \emph{quantification}, and \emph{verification}---with over $70\%$ of R queries requiring cross-region relational or quantitative visual reasoning rather than isolated single-box reading.

\subsection{Benchmark Curation and Evaluation Metrics}
\label{sec:coverage}
\label{sec:metrics}
\paragraph{Domain balance and human curation.}
\bench comprises $900$ human-curated instances ($300$~G, $304$~R, and $296$~GR), strictly deduplicated against the training pool at the source-image level and evenly balanced across six visual domains ($150$ per domain)---\emph{documents}, \emph{tables}, \emph{charts}, \emph{infographics}, \emph{user interfaces}, and \emph{natural scene photographs}---pairing dense typographic alignment with perspective distortion, cluttered backgrounds, uneven illumination, and irregular physical signage in the wild. Every benchmark instance undergoes full-split human curation: annotators verify visual unambiguity, consolidate fragmented multi-line OCR detections into coherent semantic spans while keeping distinct physical instances separate (\eg, repeated book spines or signs), and standardize ground-truth answers with canonical aliases, unit-aware numeric tolerances, and multi-item sets.

\paragraph{Evaluation metrics.}
All metrics are macro-averaged across eligible questions. \emph{Answer Score} ($\mathrm{Ans.}$) applies normalized alias matching for text, unit-aware tolerance checks for numbers, and bipartite $F_1$ for multi-item sets (we denote its R-split value as $\mathrm{Ref.}$). On G and GR, given predicted list $P = [(\hat{s}_i, \hat{b}_i)]_{i=1}^{|P|}$ (counting duplicates in $|P|$) and ground truth $T$, for pair kernel $\kappa$ taking values in $[0, 1]$, let $\pi^*_\kappa$ be the one-to-one Hungarian assignment~\cite{kuhn1955hungarian} maximizing $\sum_{(i, j) \in \pi} \kappa\bigl((\hat{s}_i, \hat{b}_i), (s_j, b_j)\bigr)$:
\begin{equation}
\mathcal{S}_{\kappa}(P, T) = \frac{2 \sum_{(i, j) \in \pi^*_\kappa} \kappa\bigl((\hat{s}_i, \hat{b}_i),\, (s_j, b_j)\bigr)}{|P| + |T|},
\label{eq:bipartite_f}
\end{equation}
with $\mathcal{S}_\kappa(\emptyset, \emptyset) = 1$. Using box Intersection-over-Union ($\operatorname{IoU}$), setting $\kappa_{\mathrm{box}} = \mathbb{I}[\operatorname{IoU}(\hat{b}_i, b_j) \ge 0.5]$ yields set-level \emph{box localization} ($\mathrm{Box}\ F_1 = \mathcal{S}_{\kappa_{\mathrm{box}}}(P, T)$). With normalized character edit similarity $\operatorname{sim}(\hat{s}_i, s_j) = 1 - \operatorname{edit}(\hat{s}_i, s_j)/\max(|\hat{s}_i|, |s_j|, 1)$ ($\operatorname{sim}(\emptyset,\emptyset)=1$), setting $\kappa_{\mathrm{evid}} = \mathbb{I}[\operatorname{IoU}(\hat{b}_i, b_j) > 0.5 \wedge \operatorname{sim}(\hat{s}_i, s_j) \ge 0.95]$ defines joint localization-and-recognition \emph{evidence grounding} ($\mathrm{Evid.}\ F_1 = \mathcal{S}_{\kappa_{\mathrm{evid}}}(P, T)$).

\section{Privilege-to-Policy Post-Training Framework}
\label{sec:baseline}

\begin{figure*}[t]
\centering
\includegraphics[width=\textwidth]{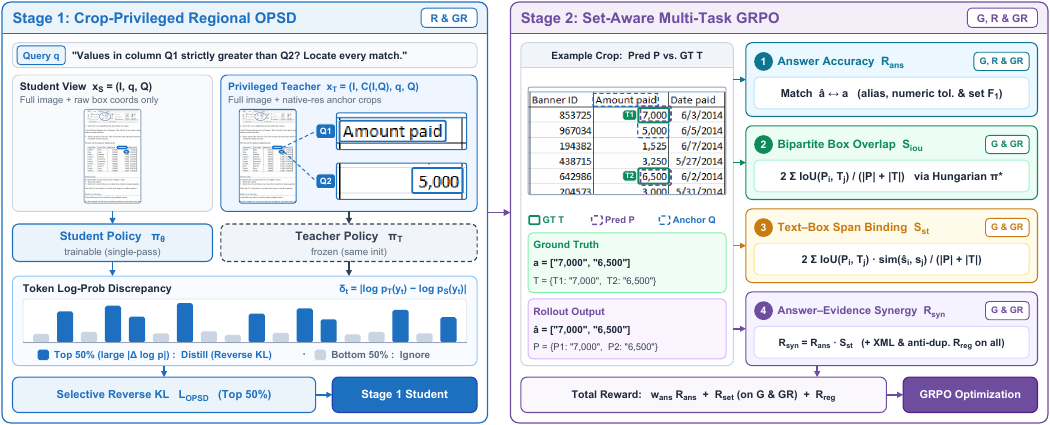}
\caption{\textbf{Overview of our privilege-to-policy post-training framework.} \emph{Stage~1 (left):} On R and GR, a frozen teacher views native-resolution anchor crops alongside the full image, distilling privileged regional perception into a single-view student via discrepancy-gated OPSD. \emph{Stage~2 (right):} From Stage~1, set-aware multi-task GRPO optimizes G, R, and GR with continuous bipartite grounding, synergy, and structural rewards.}
\label{fig:baseline}
\end{figure*}

Equipping VLMs for multi-region grounding and referring faces two coupled challenges: (i)~\emph{coordinate-conditioned perceptual ambiguity} when mapping discrete box prompts in $Q$ to dense or distorted text from a single global view (whereas test-time zooming~\cite{wu2024vstar,zheng2026deepeyes} adds multi-turn latency and fragments layout context); and (ii)~\emph{token-to-set optimization mismatch} under token-level likelihood, which neither optimizes continuous overlap nor enforces complete multi-target recovery~\cite{liu2025visualrft,shen2025vlmr1}. Directly applying reinforcement learning (RL) to the base VLM suffers from \emph{perceptually blinded exploration}: misreading small or distorted anchors across rollouts degrades within-group reward signals or harms reading fidelity while chasing box overlap. We therefore propose a two-stage framework (Figure~\ref{fig:baseline}) on our corpus (Section~\ref{sec:engine}), coupling crop-privileged self-distillation with set-aware multi-task policy optimization.

\subsection{Stage 1: Crop-Privileged Self-Distillation}
\label{sec:stage1}
We formulate asymmetric visual conditioning via OPSD~\cite{agarwal2024onpolicy,zhao2026opsd} between a trainable student $\pi_\theta$ observing $x_S = (I, q, Q)$ and a frozen, identically initialized teacher $\pi_T$ observing $x_T = (I, \mathcal{C}(I, Q), q, Q)$, where $\mathcal{C}(I, Q)$ supplies ordered native-resolution crops of $Q$ while keeping all coordinates in $I$'s global frame. Privileged cropping is applied strictly to R and GR where $Q$ is given at test time, resolving local visual ambiguity without leaking search answers; cropping unknown targets $T$ on unanchored G queries would expose ground-truth locations and induce spatial shortcut bias.

Along each stop-gradient rollout $y = (y_1, \dots, y_N) \sim \pi_{\mathrm{sg}[\theta]}(\cdot \mid x_S)$ with step distributions $p_S^{(t)} = \pi_\theta(\cdot \mid x_S, y_{<t})$ and $p_T^{(t)} = \pi_T(\cdot \mid x_T, y_{<t})$, distilling all $N$ tokens dilutes supervision across agreed structural tags. Ranking tokens without gradients by discrepancy $\delta_t = \bigl|\log p_T^{(t)}(y_t) - \log p_S^{(t)}(y_t)\bigr|$ ($\boldsymbol{\delta} = (\delta_1,\dots,\delta_N)$) pinpoints steps where sampled $y_t$ diverges from the teacher (\eg, misread digits or shifted spans). With $(1-\rho)$-quantile $\tau_{1-\rho}(\boldsymbol{\delta})$ selecting $\mathcal{I}_\rho = \{t \in [N] : \delta_t \ge \tau_{1-\rho}(\boldsymbol{\delta})\}$, we minimize reverse Kullback--Leibler (KL) divergence~\cite{gu2024minillm} through $p_S^{(t)}$:
\begin{equation}
\mathcal{L}_{\mathrm{OPSD}}(\theta) = \mathbb{E}_{y \sim \pi_{\mathrm{sg}[\theta]}} \!\biggl[ \frac{1}{|\mathcal{I}_\rho|} \sum_{t \in \mathcal{I}_\rho} D_{\mathrm{KL}}\!\bigl(p_S^{(t)} \parallel p_T^{(t)}\bigr) \biggr],
\label{eq:opsd}
\end{equation}
internalizing fine-grained regional perception into single-pass inference while preserving global context across $I$.

\subsection{Stage 2: Set-Aware Multi-Task Policy Optimization}
\label{sec:stage2}
Initialized from the Stage~1 student ($\pi_\theta \leftarrow \pi_{\mathrm{S1}}$), Stage~2 jointly optimizes G, R, and GR via GRPO~\cite{shao2024deepseekmath}. Given parsed answer $\hat{a}$ and predicted list $P = [(\hat{s}_i, \hat{b}_i)]_{i=1}^{|P|}$ (counting malformed \texttt{<ref>}/\texttt{<bbox>} tags in $|P|$) against $(a, T)$, binary $\operatorname{IoU} \ge 0.5$ thresholds yield sparse early rewards, whereas matched-pair averages let single-box outputs game precision. On $m \neq \mathrm{R}$, relaxing Eq.~\eqref{eq:bipartite_f} under maximum-IoU assignment $\pi^*_{\kappa_{\mathrm{iou}}}$ with continuous kernels $\kappa_{\mathrm{iou}} = \operatorname{IoU}(\hat{b}_i, b_j)$ and $\kappa_{\mathrm{st}} = \operatorname{IoU}(\hat{b}_i, b_j)\operatorname{sim}(\hat{s}_i, s_j)$ yields dense overlap $\mathcal{S}_{\mathrm{iou}}$ and span binding $\mathcal{S}_{\mathrm{st}}$ (evaluated on $\pi^*_{\kappa_{\mathrm{iou}}}$), whose $|P| + |T|$ denominator penalizes premature stopping ($|P| < |T|$) and over-grounding ($|P| > |T|$). Coupling answer accuracy $\mathcal{R}_{\mathrm{ans}}(\hat{a}, a) \in [0, 1]$ with $\mathcal{S}_{\mathrm{st}}$ via synergy $\mathcal{R}_{\mathrm{syn}} = \mathcal{R}_{\mathrm{ans}}\mathcal{S}_{\mathrm{st}}$ curbs ungrounded guessing without LLM judges:
\begin{equation}
\begin{aligned}
\mathcal{R}_{\mathrm{set}}(y) &= w_{\mathrm{loc}}\mathcal{S}_{\mathrm{iou}} + w_{\mathrm{txt}}\mathcal{S}_{\mathrm{st}} + w_{\mathrm{syn}}\mathcal{R}_{\mathrm{ans}}\mathcal{S}_{\mathrm{st}}, \\
\mathcal{R}_{\mathrm{reg}}(y) &= w_{\mathrm{fmt}}\mathcal{R}_{\mathrm{fmt}}(y) - w_{\mathrm{deg}}\mathcal{P}_{\mathrm{deg}}(y), \\
\mathcal{R}(y, m) &= w_{\mathrm{ans}}^{(m)}\mathcal{R}_{\mathrm{ans}} + \mathbb{I}[m \neq \mathrm{R}]\,\mathcal{R}_{\mathrm{set}}(y) + \mathcal{R}_{\mathrm{reg}}(y),
\end{aligned}
\label{eq:grpo_reward}
\end{equation}
where $w_{\mathrm{ans}}^{(m)}$ calibrates positive reward upper bounds to unity across R and G/GR, $\mathcal{R}_{\mathrm{fmt}} \in \{0, 1\}$ verifies mode-consistent XML structure ($P = \emptyset$ on R, $P \neq \emptyset$ on G/GR), and $\mathcal{P}_{\mathrm{deg}} \in [0, 1]$ penalizes duplicate boxes and tandem repetition. Over $K$ rollouts $\{y^{(k)}\}_{k=1}^{K}$ with rewards $\mathbf{r} = (r_1,\dots,r_K)$, group mean/std $(\mu_{\mathbf{r}}, \sigma_{\mathbf{r}})$, and $\widehat{A}_k = (r_k - \mu_{\mathbf{r}})/(\sigma_{\mathbf{r}} + \varepsilon)$ ($\varepsilon > 0$), we maximize the clipped GRPO surrogate~\cite{shao2024deepseekmath} regularized by $-\beta\, D_{\mathrm{KL}}(\pi_\theta \parallel \pi_{\mathrm{S1}})$, sharpening set completeness and text--box binding without eroding Stage~1 regional reading.

\section{Experiments}
\label{sec:experiments}
\begin{table*}[!t]
\centering\footnotesize
\caption{\textbf{Main evaluation on \bench across interaction modes and visual scenarios.} Grounding metrics ($\mathrm{Box}$ and $\mathrm{Evid.}\ F_1$) are evaluated at $\operatorname{IoU} \ge 0.5$. Best and second-best results are in \textbf{bold} and \underline{underlined}.}
\label{tab:main}
\setlength{\tabcolsep}{3.8pt}
\begin{tabular}{lrrrrrrrrrrrrrrrr}
\toprule
 & \multicolumn{3}{c}{G} & \multicolumn{1}{c}{R} & \multicolumn{3}{c}{GR} & \multicolumn{6}{c}{Visual Scenarios (Evid.\ $F_1$)} & \multicolumn{3}{c}{Overall} \\
\cmidrule(lr){2-4}\cmidrule(lr){5-5}\cmidrule(lr){6-8}\cmidrule(lr){9-14}\cmidrule(lr){15-17}
Model & Ans. & Box & Evid. & Ans. & Ans. & Box & Evid. & Doc. & Tab. & Chart & Info. & UI & Scene & Ans. & Box & Evid. \\
\midrule
\multicolumn{17}{l}{\textit{Proprietary VLMs}} \\
Claude Fable 5~\cite{anthropic2026claude5} & \underline{80.5} & 40.0 & 37.8 & 54.5 & 62.0 & 42.5 & 38.2 & 45.8 & 49.8 & 24.0 & 22.2 & 62.9 & 23.5 & 65.6 & 41.3 & 38.0 \\
Claude Opus 5~\cite{anthropic2026claude5} & 78.5 & 31.4 & 28.3 & 58.9 & \underline{67.7} & 44.1 & 40.4 & 44.7 & 49.9 & 31.1 & 16.6 & 27.1 & 32.2 & \underline{68.3} & 37.7 & 34.3 \\
GPT-6 Sol~\cite{openai2026gpt6} & 77.0 & 62.6 & 57.2 & 43.1 & 51.9 & 51.3 & 47.7 & 57.1 & \underline{61.4} & \underline{56.7} & \underline{43.4} & 49.5 & 44.9 & 57.3 & 57.0 & \underline{52.5} \\
Gemini 3.8 Flash~\cite{google2026gemini38} & \textbf{90.9} & 22.7 & 20.5 & \textbf{83.6} & \textbf{84.5} & \underline{53.3} & \underline{48.3} & 40.0 & 43.4 & 47.3 & 28.8 & 27.9 & 16.8 & \textbf{86.3} & 37.9 & 34.3 \\
\midrule
\multicolumn{17}{l}{\textit{Open-Weight VLMs}} \\
Qwen3-VL-8B-Instruct~\cite{bai2025qwen3vl} & 72.4 & 55.6 & 49.1 & 64.1 & 43.3 & 23.8 & 22.1 & 49.6 & 30.1 & 10.4 & 16.4 & 63.2 & 47.0 & 60.0 & 39.8 & 35.7 \\
Qwen3-VL-30B-A3B-Instruct~\cite{bai2025qwen3vl} & 62.2 & 42.9 & 36.1 & 62.0 & 37.5 & 28.8 & 23.4 & 30.6 & 29.1 & 22.0 & 25.4 & 42.7 & 30.3 & 54.0 & 35.9 & 29.8 \\
Qwen3-VL-32B-Instruct~\cite{bai2025qwen3vl} & 74.3 & \underline{72.3} & \underline{63.8} & 56.4 & 44.9 & 44.1 & 39.9 & \underline{62.9} & 56.9 & 35.2 & 32.5 & \underline{70.0} & \underline{54.1} & 58.6 & \underline{58.3} & 51.9 \\
Qwen3-VL-235B-A22B-Instruct~\cite{bai2025qwen3vl} & 76.6 & 53.3 & 48.3 & 74.8 & 51.0 & 45.5 & 40.9 & 51.7 & 54.7 & 33.8 & 35.4 & 43.5 & 45.3 & 67.6 & 49.4 & 44.6 \\
\midrule
\multicolumn{17}{l}{\textit{Specialized Grounding \& Referring VLMs}} \\
DOGR~\cite{zhou2025dogr} & 51.4 & 16.0 & 13.4 & 50.3 & 30.8 & 6.1 & 5.2 & 8.0 & 9.1 & 7.4 & 2.2 & 22.1 & 9.5 & 44.2 & 11.1 & 9.3 \\
GroundingPI-4B~\cite{yu2026groundingpi} & 3.9 & 39.9 & 5.9 & 4.2 & 3.1 & 14.7 & 2.2 & 4.1 & 1.7 & 1.7 & 2.0 & 9.4 & 6.5 & 3.7 & 27.4 & 4.0 \\
\midrule
\textbf{Ours (8B)} & 73.3 & \textbf{83.1} & \textbf{75.9} & \underline{80.1} & 50.0 & \textbf{62.3} & \textbf{58.9} & \textbf{77.4} & \textbf{63.2} & \textbf{61.1} & \textbf{61.1} & \textbf{82.6} & \textbf{61.2} & 67.9 & \textbf{72.8} & \textbf{67.5} \\
\bottomrule
\end{tabular}
\end{table*}

\subsection{Experimental Setup}
\label{sec:setup}
\paragraph{Evaluated models and external benchmarks.}
We evaluate three model categories: (i)~frontier proprietary VLMs (Claude~Fable~5 and Claude~Opus~5~\cite{anthropic2026claude5}, GPT-6~Sol~\cite{openai2026gpt6}, and Gemini~3.8~Flash~\cite{google2026gemini38}); (ii)~general open-weight VLMs across the Qwen3-VL scale family (8B, 30B-A3B, 32B, and 235B-A22B)~\cite{bai2025qwen3vl}; and (iii)~specialized grounding and referring VLMs, DOGR~\cite{zhou2025dogr} and GroundingPI-4B~\cite{yu2026groundingpi}. All models decode greedily (up to $4{,}096$ tokens); to ensure coordinate-convention fairness, model-specific spatial formats (\eg, $[y_1, x_1, y_2, x_2]$ or pixel coordinates for proprietary VLMs, and native region outputs under official prompts for specialized models) are deterministically normalized to $[0, 1000]$ $[x_1, y_1, x_2, y_2]$ prior to scoring. We further evaluate out-of-benchmark transfer under a unified evaluation pipeline with official benchmark scorers across DOGR-Bench~\cite{zhou2025dogr}, DocLocal4K~\cite{hu-etal-2024-mplug}, and OCRBench~v2~\cite{fu2025ocrbenchv2}.

\paragraph{Implementation details.}
We instantiate our framework on Qwen3-VL-8B-Instruct~\cite{bai2025qwen3vl}. Stage~1 trains on the R and GR subset for one epoch with discrepancy selection ratio $\rho = 50\%$ and learning rates $10^{-6}$ (language model and projector) and $10^{-7}$ (vision encoder). Stage~2 optimizes all G, R, and GR instances with effective rollout batch $256$, $K = 8$ rollouts at temperature $0.9$, KL coefficient $\beta = 0.04$, scale-calibrated weights $w_{\mathrm{ans}}^{(\mathrm{R})} = 0.95$ on R, $(w_{\mathrm{ans}}^{(\mathrm{G,GR})}, w_{\mathrm{loc}}, w_{\mathrm{txt}}, w_{\mathrm{syn}}) = (0.30, 0.40, 0.15, 0.10)$ on G/GR, $(w_{\mathrm{fmt}}, w_{\mathrm{deg}}) = (0.05, 0.10)$ in $\mathcal{R}_{\mathrm{reg}}$, and learning rates $5\times 10^{-7}$ and $5\times 10^{-8}$, respectively.

\subsection{Main Results and Stage-Wise Ablation}
\label{sec:main_results}
\paragraph{Overall and scenario-level performance on \bench.}
Table~\ref{tab:main} highlights three key patterns across model families. First, holistic answering and exhaustive grounding diverge sharply among proprietary VLMs: Gemini~3.8~Flash leads raw answering across all modes ($86.3$ overall) yet misses most target spans ($34.3$ $\mathrm{Evid.}\ F_1$), whereas GPT-6~Sol delivers the strongest proprietary grounding ($52.5$ $\mathrm{Evid.}\ F_1$) but lags on multi-anchor referring ($43.1$). Second, neither model scaling nor narrow specialization resolves multi-region interaction: scaling Qwen3-VL from 8B to 235B-A22B lifts overall answering to $67.6$ while leaving evidence grounding at $44.6$, whereas planar-document and coordinate-only specialists (DOGR, GroundingPI-4B) break down on cross-domain layouts, distorted scene text, or joint recognition; across all open-weight baselines, conditioning visual search on reference anchors (G $\rightarrow$ GR) triggers steep performance drops. Third, post-training the 8B backbone with our framework (\textbf{Ours}) matches 235B-A22B in overall answering ($67.9$ vs.\ $67.6$) while lifting $\mathrm{Box}\ F_1$ to $72.8$ ($+33.0$) and $\mathrm{Evid.}\ F_1$ to $67.5$ ($+31.8$), ranking first across all six visual domains. On the joint GR split, \textbf{Ours} leads all evaluated models in evidence grounding ($58.9$) and matches 235B-A22B in answering ($50.0$ vs.\ $51.0$), though complex multi-step reasoning at 8B scale still trails much larger proprietary models.

\begin{table}[!t]
\centering\footnotesize
\caption{\textbf{Ablation study of post-training paradigms and components on \bench.} All trained variants start from Qwen3-VL-8B-Instruct on the same corpus with single-pass inference. $^\dagger$Frozen teacher $\pi_T$ fed test-time crops $\mathcal{C}(I,Q)$ on R/GR ($Q\neq\emptyset$; GR: $48.8$ $\mathrm{Ans.}$, $27.2$ $\mathrm{Box}\ F_1$, $25.3$ $\mathrm{Evid.}\ F_1$).}
\label{tab:baseline_results}
\setlength{\tabcolsep}{4.9pt}
\begin{tabular}{lrrrr}
\toprule
 & \multicolumn{2}{c}{Answer Score} & \multicolumn{2}{c}{Grounding} \\
\cmidrule(lr){2-3}\cmidrule(lr){4-5}
Method & All & Ref. & Box $F_1$ & Evid.\ $F_1$ \\
\midrule
Qwen3-VL-8B-Instruct & 60.0 & 64.1 & 39.8 & 35.7 \\
\textit{+ Test-time crops ($\pi_T$)}$^\dagger$ & \notapplicable & \textit{73.1} & \notapplicable & \notapplicable \\
\midrule
+ SFT & 49.5 & 57.8 & 38.2 & 31.8 \\
+ OPSD ($\rho = 25\%$) & 64.2 & 71.0 & 44.4 & 39.3 \\
+ OPSD ($\rho = 50\%$) & 64.6 & 71.6 & 44.5 & 40.6 \\
+ OPSD ($\rho = 75\%$) & 62.8 & 68.0 & 43.7 & 39.3 \\
+ GRPO & 66.5 & 78.4 & 72.7 & 67.0 \\
\midrule
\textbf{+ OPSD ($\rho = 50\%$) + GRPO} & \textbf{67.9} & \textbf{80.1} & \textbf{72.8} & \textbf{67.5} \\
\bottomrule
\end{tabular}
\end{table}

\begin{table*}[!t]
\centering\footnotesize
\caption{\textbf{External benchmark evaluation} under a unified pipeline with official scorers: DOGR-Bench~\cite{zhou2025dogr} (in-domain for DOGR, out-of-benchmark for others), DocLocal4K~\cite{hu-etal-2024-mplug} (Read$^\dagger$: multi-granularity BLEU), and OCRBench~v2~\cite{fu2025ocrbenchv2} English subtasks (Text Grounding, VQA with Position, Text Spotting, Fine-grained Recognition). \textbf{Bold}: best; \underline{underlined}: second best.}
\label{tab:external}
\setlength{\tabcolsep}{9.75pt}
\begin{tabular}{lrrrrrrrr}
\toprule
 & \multicolumn{2}{c}{DOGR-Bench} & \multicolumn{2}{c}{DocLocal4K} & \multicolumn{4}{c}{OCRBench v2} \\
\cmidrule(lr){2-3}\cmidrule(lr){4-5}\cmidrule(lr){6-9}
Model & Grd.\ $F_1$ & Ans. & Locate & Read$^\dagger$ & Text Grd. & Pos.\ VQA & Spotting & Fine Rec. \\
\midrule
Claude Fable 5~\cite{anthropic2026claude5} & 16.5 & 47.9 & 35.1 & 15.4 & 22.6 & 59.8 & 27.6 & 39.6 \\
GPT-6 Sol~\cite{openai2026gpt6} & 17.3 & 44.5 & 54.5 & 15.2 & 49.4 & 60.3 & 45.3 & 52.5 \\
Gemini 3.8 Flash~\cite{google2026gemini38} & 19.1 & 65.5 & \textbf{81.3} & 18.3 & 37.0 & 60.6 & 6.1 & 59.6 \\
\midrule
Qwen3-VL-8B-Instruct~\cite{bai2025qwen3vl} & 22.4 & 62.6 & 33.1 & 37.9 & 51.6 & \underline{66.9} & 61.4 & 57.3 \\
Qwen3-VL-30B-A3B-Instruct~\cite{bai2025qwen3vl} & 31.8 & 41.7 & 29.1 & 42.8 & 57.0 & 59.4 & 65.6 & 60.0 \\
Qwen3-VL-32B-Instruct~\cite{bai2025qwen3vl} & 27.3 & 62.7 & 1.5 & 34.4 & \textbf{60.3} & 65.9 & \underline{67.6} & 50.8 \\
Qwen3-VL-235B-A22B-Instruct~\cite{bai2025qwen3vl} & 24.8 & 64.4 & 37.4 & \underline{45.3} & 51.5 & 65.9 & 60.4 & \underline{60.8} \\
\midrule
DOGR~\cite{zhou2025dogr} & \underline{43.4} & \textbf{71.3} & 30.1 & 22.8 & 23.4 & 5.6 & 23.4 & 28.2 \\
GroundingPI-4B~\cite{yu2026groundingpi} & 8.0 & 19.9 & 19.2 & 9.1 & 53.1 & 14.7 & 4.7 & 21.0 \\
\midrule
\textbf{Ours (8B)} & \textbf{44.2} & \underline{69.1} & \underline{59.3} & \textbf{52.9} & \underline{59.8} & \textbf{68.7} & \textbf{70.2} & \textbf{67.1} \\
\bottomrule
\end{tabular}
\end{table*}

\paragraph{Stage-wise ablation of our framework.}
Table~\ref{tab:baseline_results} isolates each component on Qwen3-VL-8B-Instruct. Supplying native-resolution anchor crops at test time ($\pi_T$) confirms that local perceptual resolution bottlenecks referring ($64.1 \rightarrow 73.1$ $\mathrm{Ref.}$), yet extra crop tokens alone leave global multi-target localization weak ($27.2$ GR $\mathrm{Box}\ F_1$). Conversely, standard supervised fine-tuning (+~SFT) degrades both answering and grounding, as uniform token-level cross-entropy over serialized box sequences impairs general reasoning without optimizing set-level overlap. With \emph{zero} test-time crops, single-pass Stage~1 OPSD ($\rho = 50\%$) internalizes most of $\pi_T$'s referring gain ($71.6$ $\mathrm{Ref.}$) while preserving an unfragmented global coordinate frame, outperforming both sparser ($\rho = 25\%$) and noisier ($\rho = 75\%$) token selection. Finally, while standalone multi-task GRPO drives the main leap in set-level grounding via bipartite rewards, direct RL without perceptual warm-up leaves referring and overall answering at $78.4$ and $66.5$; initializing GRPO from the Stage~1 student combines local anchor reading with set-level optimization, achieving the best score on every metric ($80.1$ $\mathrm{Ref.}$, $67.9$ $\mathrm{All}$).

\paragraph{Generalization to external benchmarks.}
Table~\ref{tab:external} evaluates out-of-benchmark transfer across DOGR-Bench, DocLocal4K, and OCRBench~v2. Under normalized coordinates, Gemini~3.8~Flash ($81.3$, first) and GPT-6~Sol localize isolated single spans accurately on DocLocal4K $\mathrm{Locate}$ yet fall below $20.0$ grounded $F_1$ on multi-granular DOGR-Bench, indicating that their bottleneck on \bench reflects incomplete multi-target recovery rather than coordinate syntax. Meanwhile, narrow specialists transfer brittlely across task boundaries: DOGR performs strongly in-domain ($43.4$ $\mathrm{Grd.}\ F_1$) but drops sharply on DocLocal4K and OCRBench~v2 position VQA, whereas GroundingPI-4B localizes text boxes without preserving recognition fidelity on spotting. Without benchmark-specific fine-tuning, \textbf{Ours} matches in-domain DOGR on DOGR-Bench ($44.2$ $\mathrm{Grd.}\ F_1$), substantially advances DocLocal4K localization and recognition ($59.3$ / $52.9$), and leads open-weight models across OCRBench~v2.

\subsection{Diagnostic Capability Analysis}
\label{sec:analysis}

\paragraph{Holistic shortcutting and multi-region disambiguation.}
Inspecting prediction behaviors across modes (full breakdowns and qualitative cases in the supplementary material) reveals why holistic VQA accuracy masks spatial failures. On G and GR, base VLMs frequently infer the right answer from global layout gist while emitting misbound, shifted, or incomplete boxes ($36.5\%$ of Qwen3-VL-8B's correct answers achieve zero box overlap at $\operatorname{IoU} \ge 0.5$), such as latching onto adjacent table rows or confusable chart legends, and recall drops further when queries require exhaustive multi-target sets ($|T| \ge 2$). Meanwhile, on multi-anchor R and GR queries, base models often confuse neighboring cells, dense axis ticks, or repeated UI controls when conditioned solely on raw coordinates. Crop-privileged distillation sharpens local anchor discrimination in a single global pass, while bipartite matching with multiplicative answer--evidence synergy curbs ungrounded shortcutting (below $3\%$) and drives complete set recovery.

\paragraph{Exact quantitative aggregation and wild scene text.}
Two intrinsic challenges remain prominent on \bench. First, on \emph{quantification}, set-level evidence grounding more than doubles ($32.9 \rightarrow 71.8$) while exact numerical accuracy reaches $42.5$: whereas set-level $F_1$ rewards partial recovery, exact counting and multi-region arithmetic tolerate zero error---missing a single qualifying instance or misreading one dense digit invalidates the final aggregate even when nearly all targets are localized. Second, while evidence grounding closely tracks box localization on clean digital layouts such as documents and UIs, in-the-wild scene photographs exhibit a $13.8$-point recognition gap ($75.0$ $\mathrm{Box}\ F_1$ vs.\ $61.2$ $\mathrm{Evid.}\ F_1$) under perspective foreshortening, uneven illumination, and background clutter, underscoring fine-grained recognition in unconstrained scenes as a key frontier for multimodal grounding.

\section{Conclusion}
\label{sec:conclusion}

We presented a scalable multi-region visual-text data engine that decouples spatial query synthesis from coordinate regression via symbolic region indexing and dual-stage verification, constructing both a large-scale (${\sim}96\mathrm{K}$) training corpus and \bench, a human-curated benchmark across six graphic and scene domains. Pairing dense digital layouts with geometrically distorted scene text in the wild, \bench exposes fundamental bottlenecks of modern VLMs in exhaustive multi-target grounding and multi-region visual reasoning. To address these challenges, we proposed a privilege-to-policy post-training framework coupling crop-privileged regional OPSD over high-discrepancy tokens with set-aware multi-task GRPO, substantially advancing multi-target grounding, relational referring, and evidence-consistent visual reasoning across \bench and external benchmarks.


{\small
\bibliographystyle{ieeenat_fullname}
\bibliography{references}
}

\clearpage
\maketitlesupplementary
\appendix
\renewcommand{\thesection}{\Alph{section}}
\renewcommand{\thetable}{S\arabic{table}}
\renewcommand{\thefigure}{S\arabic{figure}}
\renewcommand{\theequation}{S\arabic{equation}}
\renewcommand{\theHtable}{S\arabic{table}}
\renewcommand{\theHfigure}{S\arabic{figure}}
\renewcommand{\theHequation}{S\arabic{equation}}
\setcounter{table}{0}
\setcounter{figure}{0}
\setcounter{equation}{0}


\newcommand{\TableSBenchmarkComposition}{%
\begin{table*}[t]
\centering\footnotesize
\caption{\textbf{Composition of \bench across visual domains, reasoning operations, and answer formats} ($900$ instances over $899$ source images; $150$ per domain). Modes denote Grounding (G), Referring (R), and Grounding + Referring (GR).}
\label{tab:supp_composition}
\setlength{\tabcolsep}{7.2pt}
\begin{tabular}{lrrrr@{\hspace{18pt}}lrrrr}
\toprule
\multicolumn{5}{c}{\textbf{(a) Visual Domains $\times$ Interaction Modes}} & \multicolumn{5}{c}{\textbf{(b) Visual Reasoning Operations $\times$ Interaction Modes}} \\
\cmidrule(r{18pt}){1-5}\cmidrule(l){6-10}
Visual Domain & G & R & GR & Total & Reasoning Operation & G & R & GR & Total \\
\midrule
Documents (\emph{DocLayNet}) & 69 & 42 & 39 & 150 & Cross-Region Association & 56 & 117 & 55 & 228 \\
Tables (\emph{DocLayNet}) & 39 & 34 & 77 & 150 & Comparison \& Ranking & 58 & 70 & 84 & 212 \\
Charts (\emph{ReachQA}) & 6 & 62 & 82 & 150 & Target Retrieval & 109 & 0 & 71 & 180 \\
Infographics (\emph{InfographicVQA}) & 49 & 46 & 55 & 150 & Quantification & 73 & 26 & 75 & 174 \\
User Interfaces (\emph{WebUI}) & 70 & 67 & 13 & 150 & Region Understanding & 0 & 82 & 0 & 82 \\
Natural Scenes (\emph{HierText}) & 67 & 53 & 30 & 150 & Verification & 4 & 9 & 11 & 24 \\
\midrule
\textbf{Total Instances} & \textbf{300} & \textbf{304} & \textbf{296} & \textbf{900} & \multicolumn{5}{l}{\textbf{Answer Formats:} Text $483$ ($1$ ordered), Numeric $237$, Set $180$} \\
\bottomrule
\end{tabular}
\end{table*}
}

\newcommand{\TableSCardinalityAndFunnel}{%
\begin{table*}[t]
\centering\footnotesize
\begin{minipage}[t]{0.485\textwidth}
\centering
\caption{\textbf{Spatial cardinality of input anchors $Q$ and target sets $T$ in \bench} ($53.7\%$ $|Q|\!\ge\!2$ on R/GR; $55.9\%$ $|T|\!\ge\!2$ on G/GR, including $171$ complete-set queries).}
\label{tab:supp_cardinality}
\setlength{\tabcolsep}{2.4pt}
\begin{tabular}{lrrrrr}
\toprule
Mode / Subset & $|Q|\!=\!1$ & $|Q|\!\ge\!2$ & $|T|\!=\!1$ & $|T|\!\in\![2,3]$ & $|T|\!\ge\!4$ \\
\midrule
G ($300$) & \notapplicable & \notapplicable & 118 & 117 & 65 \\
R ($304$) & 125 & 179 & \notapplicable & \notapplicable & \notapplicable \\
GR ($296$) & 153 & 143 & 145 & 108 & 43 \\
\midrule
\textbf{Total} & \textbf{278} & \textbf{322} & \textbf{263} & \textbf{225} & \textbf{108} \\
\textit{Complete ($94$G/$77$GR)} & \textit{45} & \textit{32} & \textit{3} & \textit{102} & \textit{66} \\
\bottomrule
\end{tabular}
\end{minipage}\hfill
\begin{minipage}[t]{0.485\textwidth}
\centering
\caption{\textbf{Stage-by-stage pass rates of our multi-region training-corpus engine across all five public source corpora} (Gate~A: spatial resolver; Gate~B: Kimi-K3 visual audit; Cum.\ Yield: stage product).}
\label{tab:supp_funnel}
\setlength{\tabcolsep}{4.6pt}
\begin{tabular}{lrrrr}
\toprule
Source Corpus & Cand.\ Gen. & Gate A & Gate B & Cum.\ Yield \\
\midrule
DocLayNet~\cite{pfitzmann2022doclaynet} & 100.0\% & 96.0\% & 92.7\% & 89.0\% \\
ReachQA~\cite{he2025reachqa} & 97.3\% & 98.7\% & 95.0\% & 91.2\% \\
InfographicVQA~\cite{mathew2022infographicvqa} & 99.9\% & 96.1\% & 92.8\% & 89.2\% \\
WebUI~\cite{wu2023webui} & 99.1\% & 97.0\% & 89.2\% & 85.7\% \\
HierText~\cite{long2022towards} & 99.8\% & 95.2\% & 87.0\% & 82.6\% \\
\midrule
\textbf{Overall Engine Pool} & \textbf{99.0\%} & \textbf{96.8\%} & \textbf{91.6\%} & \textbf{87.8\%} \\
\bottomrule
\end{tabular}
\end{minipage}
\end{table*}
}

\newcommand{\TableSHyperparams}{%
\begin{table*}[t]
\centering\footnotesize
\caption{\textbf{Training hyperparameters, controlled-ablation schedules, and evaluation settings.}}
\label{tab:supp_hyperparams}
\setlength{\tabcolsep}{7.0pt}
\begin{tabular}{llL{8.9cm}}
\toprule
Component & Hyperparameter & Value \& Specification \\
\midrule
\multirow{3}{*}{Common Setup}
  & Backbone \& Precision & Qwen3-VL-8B-Instruct~\cite{bai2025qwen3vl} (LLM, ViT, projector unfrozen), BF16, ZeRO-2 \\
  & Visual Budget \& Coords & Dynamic resolution up to \texttt{max\_pixels} $= 4{,}816{,}896$; normalized $[0, 1000]$ $[x_1, y_1, x_2, y_2]$ coordinates \\
  & Corpus \& Decoding & $95{,}662$ verified instances (${\sim}49\mathrm{K}$ G, ${\sim}12\mathrm{K}$ R, ${\sim}35\mathrm{K}$ GR; ${\sim}47\mathrm{K}$ R+GR); greedy decoding ($\text{temp.} = 0$, \texttt{max\_tokens} $= 4{,}096$) \\
\midrule
\multirow{2}{*}{Controlled $+~\text{SFT}$}
  & Objective \& Corpus & Standard response-only token cross-entropy over all $95{,}662$ G/R/GR instances ($1$ epoch, identical visual budget) \\
  & Schedule \& LRs & $5\%$ warm-up, cosine decay; $10^{-5}$ (LLM/projector), $10^{-6}$ (ViT) \\
\midrule
\multirow{3}{*}{Stage 1: OPSD}
  & Subset \& Teacher $\pi_T$ & ${\sim}47\mathrm{K}$ R and GR instances ($Q \neq \emptyset$); frozen Qwen3-VL-8B-Instruct fed $(I, \mathcal{C}(I, Q), q, Q)$ \\
  & Token Selection & Top $\rho = 50\%$ response token positions by $|\log p_T^{(t)}(y_t) - \log p_S^{(t)}(y_t)|$; reverse KL \\
  & Schedule \& LRs & $1$ epoch, $5\%$ warm-up, cosine decay; $10^{-6}$ (LLM/projector), $10^{-7}$ (ViT) \\
\midrule
\multirow{4}{*}{Stage 2: GRPO}
  & Initialization \& Rollouts & Stage~1 student $\pi_{\mathrm{S1}}$ across all $95{,}662$ G/R/GR instances; rollout batch $256$, $K = 8$, temp.\ $0.9$, $\beta = 0.04$ \\
  & Task Reward Weights & R: $w_{\mathrm{ans}}^{(\mathrm{R})} = 0.95$; G/GR: $(w_{\mathrm{ans}}^{(\mathrm{G,GR})}, w_{\mathrm{loc}}, w_{\mathrm{txt}}, w_{\mathrm{syn}}) = (0.30, 0.40, 0.15, 0.10)$ \\
  & Structural Regularization & $(w_{\mathrm{fmt}}, w_{\mathrm{deg}}) = (0.05, 0.10)$ for XML structure check $\mathcal{R}_{\mathrm{fmt}}$ and anti-duplication $\mathcal{P}_{\mathrm{deg}}$ \\
  & LRs \& Standalone RL & $5 \times 10^{-7}$ (LLM/projector), $5 \times 10^{-8}$ (ViT); standalone $+~\text{GRPO}$ trains on the same $95{,}662$ corpus directly from Qwen3-VL-8B-Instruct \\
\bottomrule
\end{tabular}
\end{table*}
}

\newcommand{\TableSOperationDomain}{%
\begin{table*}[t]
\centering\footnotesize
\caption{\textbf{Referring and grounding breakdown by visual reasoning operation and visual domain across Table~\ref{tab:baseline_results} ablation stages on \bench.} Referring ($\mathrm{Ref.}$) is macro-averaged over R ($N_{\mathrm{ref}} = 304$; note small-$n$ discreteness on Quantification $N_{\mathrm{ref}}=26$ and Verification $N_{\mathrm{ref}}=9$); $\mathrm{Box}\ F_1$ ($\operatorname{IoU} \ge 0.5$) and $\mathrm{Evid.}\ F_1$ ($\operatorname{IoU} > 0.5$, $\operatorname{sim} \ge 0.95$) are macro-averaged over G and GR ($N_{\mathrm{grd}} = 596$). Best results in each slice are in \textbf{bold}.}
\label{tab:supp_op_domain}
\setlength{\tabcolsep}{4.6pt}
\begin{tabular}{lrr@{\hspace{10pt}}rrr@{\hspace{10pt}}rrr@{\hspace{10pt}}rrr@{\hspace{10pt}}rrr}
\toprule
 & & & \multicolumn{3}{c}{Qwen3-VL-8B-Instruct~\cite{bai2025qwen3vl}} & \multicolumn{3}{c}{+ OPSD ($\rho = 50\%$)} & \multicolumn{3}{c}{+ GRPO} & \multicolumn{3}{c}{\textbf{Ours (OPSD + GRPO)}} \\
\cmidrule(r{10pt}){4-6}\cmidrule(r{10pt}){7-9}\cmidrule(r{10pt}){10-12}\cmidrule(l){13-15}
Slice & $N_{\mathrm{ref}}$ & $N_{\mathrm{grd}}$ & Ref. & Box & Evid. & Ref. & Box & Evid. & Ref. & Box & Evid. & Ref. & Box & Evid. \\
\midrule
\multicolumn{15}{l}{\textit{By Visual Reasoning Operation}} \\
Target Retrieval & 0 & 180 & \notapplicable & 40.2 & 33.7 & \notapplicable & 46.2 & 40.7 & \notapplicable & \textbf{73.5} & \textbf{68.4} & \notapplicable & 72.8 & 67.3 \\
Region Understanding & 82 & 0 & 67.1 & \notapplicable & \notapplicable & 78.0 & \notapplicable & \notapplicable & 88.6 & \notapplicable & \notapplicable & \textbf{91.1} & \notapplicable & \notapplicable \\
Cross-Region Association & 117 & 111 & 63.0 & 46.5 & 43.6 & 74.1 & 52.0 & 49.1 & \textbf{83.6} & \textbf{79.2} & \textbf{72.8} & \textbf{83.6} & 78.0 & 71.5 \\
Comparison \& Ranking & 70 & 142 & 68.6 & 37.5 & 35.1 & 72.9 & 41.0 & 38.6 & 75.7 & \textbf{62.9} & 57.7 & \textbf{81.4} & 61.9 & \textbf{58.7} \\
Quantification & 26 & 148 & \textbf{50.0} & 36.8 & 32.9 & 38.5 & 40.4 & 35.9 & 34.6 & 75.9 & 69.2 & 34.6 & \textbf{78.3} & \textbf{71.8} \\
Verification & 9 & 15 & 55.6 & 36.0 & 36.0 & \textbf{66.7} & 41.4 & 41.4 & \textbf{66.7} & 77.2 & 73.8 & 55.6 & \textbf{82.7} & \textbf{79.4} \\
\midrule
\multicolumn{15}{l}{\textit{By Visual Domain}} \\
Documents & 42 & 108 & 61.9 & 54.0 & 49.6 & 73.8 & 60.8 & 57.1 & \textbf{83.3} & \textbf{82.0} & 77.1 & \textbf{83.3} & \textbf{82.0} & \textbf{77.4} \\
Tables & 34 & 116 & 49.4 & 33.7 & 30.1 & 70.0 & 43.7 & 39.7 & 70.0 & 59.7 & 58.3 & \textbf{78.8} & \textbf{64.9} & \textbf{63.2} \\
Charts & 62 & 88 & 62.8 & 10.9 & 10.4 & 74.0 & 13.5 & 13.5 & 77.4 & \textbf{64.3} & \textbf{62.6} & \textbf{82.3} & 61.7 & 61.1 \\
Infographics & 46 & 104 & 56.5 & 17.5 & 16.4 & 69.6 & 22.2 & 20.9 & \textbf{78.3} & \textbf{69.3} & \textbf{63.3} & 76.1 & 66.7 & 61.1 \\
User Interfaces & 67 & 83 & 73.1 & 69.5 & 63.2 & 68.7 & 70.4 & 66.2 & 77.1 & 87.7 & 81.7 & \textbf{78.6} & \textbf{88.4} & \textbf{82.6} \\
Natural Scenes & 53 & 97 & 71.7 & 55.8 & 47.0 & 73.6 & 57.3 & 47.1 & \textbf{83.0} & \textbf{76.3} & \textbf{61.5} & 81.1 & 75.0 & 61.2 \\
\midrule
\textbf{Overall \bench} & \textbf{304} & \textbf{596} & 64.1 & 39.8 & 35.7 & 71.6 & 44.5 & 40.6 & 78.4 & 72.7 & 67.0 & \textbf{80.1} & \textbf{72.8} & \textbf{67.5} \\
\bottomrule
\end{tabular}
\end{table*}
}

\newcommand{\TableSSlicesAndCI}{%
\begin{table*}[t]
\centering\footnotesize
\caption{\textbf{Anchor/target cardinality slices, center-in-box $F_1$, complete-set recovery, ungrounded-answer rates, and $95\%$ bootstrap confidence intervals} ($1{,}000$ non-parametric resamples over $899$ source images). \emph{Rec.\ by $|T|$} is G+GR target recall at $\operatorname{IoU} \ge 0.5$ ($|T|\!=\!1$: $n=263$; $|T|\!\ge\!2$: $n=333$); \emph{Pt.\ $F_1$} scores bipartite matching by whether each predicted box center falls inside a ground-truth box ($n=596$). Among correctly answered G/GR items ($A \ge 0.99$), \emph{ZH.5} has zero matched boxes at $\operatorname{IoU} \ge 0.5$ (matching Section~\ref{sec:analysis} of the main paper), and \emph{ZOv} is its strictly disjoint subset ($\max \operatorname{IoU} = 0$). Valid \texttt{<answer>} extraction over all $900$ items is $99.6\%$ on Gemini~3.8~Flash, $99.9\%$ on GPT-6~Sol, and $100.0\%$ on the other seven models.}
\label{tab:supp_slices_ci}
\setlength{\tabcolsep}{2.4pt}
\begin{tabular}{lrrrrrrrrrrrrr}
\toprule
 & \multicolumn{2}{c}{R by $|Q|$} & \multicolumn{2}{c}{GR by $|Q|$} & \multicolumn{2}{c}{Rec.\ by $|T|$} & \multicolumn{1}{c}{Center} & \multicolumn{2}{c}{Complete} & \multicolumn{2}{c}{Ungrnd.$\downarrow$} & \multicolumn{2}{c}{Grounding ($95\%$ CI)} \\
\cmidrule(lr){2-3}\cmidrule(lr){4-5}\cmidrule(lr){6-7}\cmidrule(lr){8-8}\cmidrule(lr){9-10}\cmidrule(lr){11-12}\cmidrule(l){13-14}
Model & $1$ & ${\ge}2$ & $1$ & ${\ge}2$ & $1$ & ${\ge}2$ & Pt.\ $F_1$ & Cov. & Ex. & ZH.5 & ZOv & Box $F_1$ & Evid.\ $F_1$ \\
\midrule
\multicolumn{14}{l}{\textit{Proprietary VLMs}} \\
Claude Fable 5~\cite{anthropic2026claude5} & 70.9 & 43.0 & 44.4 & 40.5 & 38.0 & 44.1 & 56.0 & 30.4 & 29.8 & 50.7\% & 23.6\% & $41.3$ {\scriptsize[37.5, 45.0]} & $38.0$ {\scriptsize[34.4, 41.6]} \\
Claude Opus 5~\cite{anthropic2026claude5} & 62.4 & 56.4 & 45.7 & 42.2 & 33.1 & 42.0 & 54.0 & 31.0 & 29.2 & 52.7\% & 27.4\% & $37.7$ {\scriptsize[34.0, 41.5]} & $34.3$ {\scriptsize[30.5, 37.8]} \\
GPT-6 Sol~\cite{openai2026gpt6} & 50.8 & 37.8 & 50.7 & 51.9 & 59.7 & 56.4 & 68.5 & 47.4 & 43.3 & 24.2\% & 11.0\% & $57.0$ {\scriptsize[53.6, 60.8]} & $52.5$ {\scriptsize[48.7, 56.3]} \\
Gemini 3.8 Flash~\cite{google2026gemini38} & 78.4 & \textbf{87.2} & 49.1 & 57.7 & 46.0 & 31.9 & 44.2 & 31.6 & 30.4 & 59.6\% & 48.2\% & $37.9$ {\scriptsize[34.4, 41.7]} & $34.3$ {\scriptsize[31.2, 38.3]} \\
\midrule
\multicolumn{14}{l}{\textit{Open-Weight VLMs \& Post-Trained 8B Variants}} \\
Qwen3-VL-235B~\cite{bai2025qwen3vl} & 79.1 & 71.8 & 50.1 & 40.6 & 51.7 & 50.8 & 58.5 & 44.4 & 33.9 & 32.4\% & 21.2\% & $49.4$ {\scriptsize[45.6, 53.2]} & $44.6$ {\scriptsize[40.9, 48.6]} \\
Qwen3-VL-8B~\cite{bai2025qwen3vl} & 63.9 & 64.1 & 30.3 & 16.7 & 43.3 & 38.3 & 54.5 & 25.1 & 17.5 & 36.5\% & 12.2\% & $39.8$ {\scriptsize[36.3, 43.5]} & $35.7$ {\scriptsize[31.8, 38.7]} \\
+ OPSD ($\rho = 50\%$) & 73.5 & 70.3 & 36.6 & 23.1 & 47.5 & 43.5 & 58.2 & 29.8 & 21.6 & 31.9\% & 10.6\% & $44.5$ {\scriptsize[40.8, 48.2]} & $40.6$ {\scriptsize[36.3, 43.4]} \\
+ GRPO & 82.4 & 75.7 & \textbf{66.7} & 58.7 & \textbf{70.7} & 78.9 & 74.3 & \textbf{64.9} & 43.3 & \textbf{2.9\%} & \textbf{1.0\%} & $72.7$ {\scriptsize[69.4, 75.7]} & $67.0$ {\scriptsize[63.5, 69.9]} \\
\textbf{Ours (OPSD + GRPO)} & \textbf{85.6} & 76.2 & 65.0 & \textbf{59.4} & 70.0 & \textbf{79.0} & \textbf{74.4} & 64.3 & \textbf{43.9} & 3.5\% & 1.6\% & $\mathbf{72.8}$ {\scriptsize[69.4, 75.7]} & $\mathbf{67.5}$ {\scriptsize[64.0, 70.7]} \\
\bottomrule
\end{tabular}
\end{table*}
}

\noindent This supplementary material presents extended benchmark statistics and a six-domain visual gallery (Appendix~\ref{sec:supp_benchmark}), data-engine contracts, retention funnels, benchmark curation, and licensing details (Appendix~\ref{sec:supp_engine}), training schedules, verbatim evaluation prompts, and coordinate normalization protocols (Appendix~\ref{sec:supp_implementation}), quantitative localization/completeness diagnostics and bootstrap intervals (Appendix~\ref{sec:supp_diagnostics}), and qualitative comparisons alongside failure cases (Appendix~\ref{sec:supp_qualitative}).

\section{Benchmark Statistics and Visual Gallery}
\label{sec:supp_benchmark}

\TableSBenchmarkComposition

\begin{figure*}[t]
\centering
\includegraphics[width=\textwidth]{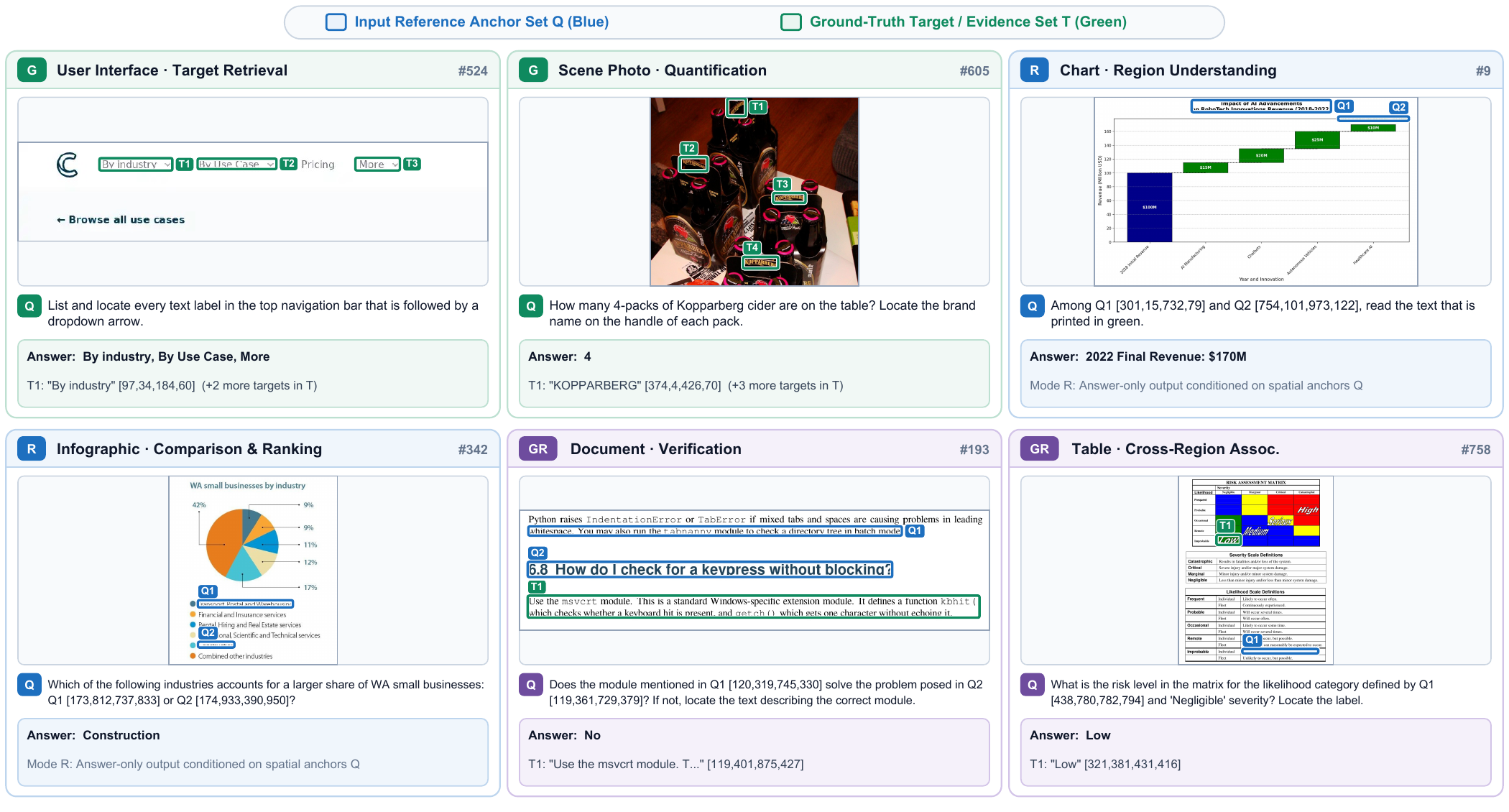}
\caption{\textbf{Extended visual gallery of \bench across all six domains, six reasoning operations, and three interaction modes} (disjoint from Figure~\ref{fig:interactions} of the main paper). Blue boxes ($Q_i$) mark input reference anchors; green boxes ($T_j$) mark ground-truth target or supporting spans.}
\label{fig:supp_gallery}
\end{figure*}

\paragraph{Composition, cardinality, and metric details.}
Tables~\ref{tab:supp_composition} and~\ref{tab:supp_cardinality} summarize the joint composition and spatial cardinality of \bench ($900$ instances over $899$ source images). Relational and quantitative operations (\emph{association}, \emph{comparison and ranking}, \emph{quantification}, and \emph{verification}) account for $70.9\%$ ($638/900$) of the benchmark and $73.0\%$ ($222/304$) of Referring (R) queries. Over half of anchor-conditioned queries supply multiple input boxes ($|Q|\ge 2$: $322/600 = 53.7\%$), and $55.9\%$ ($333/596$) of grounding queries require multiple target spans ($|T|\ge 2$), including $108$ dense instances with $4$--$12$ targets and $171$ complete-set queries ($94$ in G and $77$ in GR); across GR as a whole, $62$ instances simultaneously have $|Q|\ge 2$ and $|T|\ge 2$. Ground-truth answers follow the three deterministic scoring modes in Section~\ref{sec:metrics} of the main paper: normalized canonical text ($483$, including $1$ ordered sequence scored by exact ordered match), numeric scalars ($237$, using exact match for integer instance counts and unit-aware tolerances for continuous or rounded quantities), and multi-item sets scored by bipartite $F_1$ while preserving physical multiplicity ($180$). In $\mathrm{Evid.}\ F_1$ ($\operatorname{IoU} > 0.5 \wedge \operatorname{sim} \ge 0.95$), up to one character edit is permitted only on spans of length $\ge 20$, requiring exact character transcription on shorter numbers and identifiers. Figure~\ref{fig:supp_gallery} shows six examples across all six domains and operations: UI dropdown retrieval (\texttt{\#524}), tabletop pack counting in a natural scene (\texttt{\#605}), color-conditioned text readout on a waterfall chart (\texttt{\#9}), multi-anchor infographic comparison (\texttt{\#342}), document claim verification (\texttt{\#193}), and risk-matrix cell association (\texttt{\#758}).

\section{Data Engine Contracts, Curation, and Licensing}
\label{sec:supp_engine}

\TableSCardinalityAndFunnel

Prompts~S1 and~S2 summarize our symbolic role-aware synthesis contract and cross-model visual verification checklist (Section~\ref{sec:engine} of the main paper), and Table~\ref{tab:supp_funnel} reports stage-by-stage pass rates for the ${\sim}96\mathrm{K}$ training-corpus synthesis funnel across all five public source corpora~\cite{pfitzmann2022doclaynet,he2025reachqa,mathew2022infographicvqa,wu2023webui,long2022towards}. Deterministic coordinate resolution in Gate~A passes $96.8\%$ of generated candidates, and Kimi-K3~\cite{kimiteam2026kimik3} Gate~B passes $91.6\%$ ($89.2\%$ on web interfaces and $87.0\%$ on natural scenes), yielding $87.8\%$ cumulative yield ($95{,}662$ verified training instances across $65{,}924$ images).

\paragraph{Benchmark curation and licensing.}
For \bench, candidate images are held out from the training pool at the source-image level (by both file SHA-256 and \texttt{image\_group} identifier) prior to human review. Every benchmark item undergoes full-split human curation, including targeted revisions or candidate replacements on $96$ instances, consolidation of wrapped multi-line OCR fragments into semantic spans, canonical alias/unit standardization, and instance-level completeness verification on all $171$ complete-set queries. All visual assets in \bench and our training corpus originate unmodified from five peer-reviewed public benchmarks---DocLayNet~\cite{pfitzmann2022doclaynet}, ReachQA~\cite{he2025reachqa}, InfographicVQA~\cite{mathew2022infographicvqa}, WebUI~\cite{wu2023webui}, and HierText~\cite{long2022towards}---and our annotations and evaluation suite will be released for academic research under their respective source terms.

\begin{figure*}[t]
\centering
\begin{minipage}[t]{0.49\textwidth}\kern0pt
\promptbox{Prompt S1: Role-Aware Synthesis}{Qwen3.5-397B}{
\textbf{[Inputs]} Image $I$; PP-OCRv6 registry \{\texttt{ocr\_id}, \texttt{text}, \texttt{bbox}\}; assigned \texttt{task\_family} $\in \{\mathrm{G},\mathrm{R},\mathrm{GR}\}$ and \texttt{task\_basis}.\\[2pt]
\textbf{[Core Rules]}\\
1. Reference existing \texttt{ocr\_ids} only; never regress raw coordinates. Return \texttt{no\_candidate} if unsupported.\\
2. Partition handles into disjoint \texttt{input\_groups} (\texttt{q1, q2, ...}) and \texttt{output\_groups} (\texttt{t1, t2, ...}), keeping mediating layout cues unannotated and avoiding answer leakage.\\
3. Group multi-atom spans in reading order without truncating multiline labels or merging distinct physical instances.\\
4. Reject \texttt{q\_i} union rectangles that clip neighboring words or enclose competing spans without a visual qualifier.\\
5. Emit JSON with \texttt{question}, canonical \texttt{answer}, typed \texttt{answer\_spec}, symbolic handle groups, and \texttt{status}.
}
\end{minipage}\hfill
\begin{minipage}[t]{0.49\textwidth}\kern0pt
\promptbox{Prompt S2: 9-Point Visual Audit}{Kimi-K3 (Gate B)}{
\textbf{[Inputs]} Rendered image $I$ with materialized boxes; candidate question, answer, \texttt{answer\_spec}, and resolved $(Q, T)$ spans.\\[2pt]
\textbf{[Mandatory Criteria (All Applicable Must Pass)]}\\
1. \texttt{image\_grounded}: Key text is visibly legible without occlusion or coordinate-only shortcuts.\\
2. \texttt{answer\_correct} \& 3. \texttt{answer\_spec\_correct}: Factually exact answer and compliant type/multiplicity.\\
4. \texttt{question\_clear}: Unambiguous scope on $I$ with zero competing readings or leaked answers.\\
5. \texttt{family\_valid}: Valid $(Q, T)$ signature for G, R, or GR.\\
6. \texttt{regions\_correct} \& 7. \texttt{groups\_correct}: Exact span granularity and multiline reading-order merges.\\
8. \texttt{targets\_complete}: G/GR outputs include \emph{all and only} qualifying instances on $I$.\\
9. \texttt{reference\_necessary}: Every anchor in $Q$ is essential.
}
\end{minipage}
\end{figure*}

\section{Training and Evaluation Protocol}
\label{sec:supp_implementation}

\TableSHyperparams

\paragraph{Training schedules and controlled ablations.}
Table~\ref{tab:supp_hyperparams} lists the hyperparameters and training schedules for our framework and controlled baselines on Qwen3-VL-8B-Instruct~\cite{bai2025qwen3vl} (Sections~\ref{sec:baseline} and~\ref{sec:setup} of the main paper). In Stage~1 OPSD ($1$ epoch over the ${\sim}47\mathrm{K}$ R and GR instances), $x_T$ prepends $1$--$4$ native-RGB anchor crops $\mathcal{C}(I, Q)$ alongside global image $I$; along each on-policy student rollout $y \sim \pi_{\mathrm{sg}[\theta]}(\cdot \mid x_S)$, the trainer selects the top $\rho = 50\%$ response token positions by $|\log p_T^{(t)}(y_t) - \log p_S^{(t)}(y_t)|$ and minimizes reverse KL. Evaluating the zero-training privileged teacher $\pi_T$ directly across all $600$ R and GR test instances ($1{,}023$ anchor crops, $2$--$5$ images per prompt) yields $99.83\%$ format validity and lifts referring ($\mathrm{Ref.}$) from $64.1$ to $73.1$, while leaving GR localization at $27.2$ $\mathrm{Box}\ F_1$ ($25.3$ $\mathrm{Evid.}\ F_1$). Stage~2 GRPO~\cite{shao2024deepseekmath} initializes from $\pi_{\mathrm{S1}}$ and optimizes all $95{,}662$ G, R, and GR instances. In Table~\ref{tab:baseline_results} of the main paper, both $+~\text{SFT}$ ($10^{-5}$ LLM/projector, $10^{-6}$ ViT, response-only cross-entropy) and standalone $+~\text{GRPO}$ train on the identical $95{,}662$ corpus and visual pixel budget directly from Qwen3-VL-8B-Instruct.

\begin{figure*}[t]
\centering
\begin{minipage}[t]{0.49\textwidth}\kern0pt
\promptbox{Prompt S3: Benchmark Evaluation Prompt}{REGARD (Mode R)}{
\textbf{[System Message]}\\
Answer the question based on the provided image.\\
Follow the output format specified below.\\[2pt]
\relax[Output format: TAG]\\
First output exactly one nonempty <answer>...</answer> block and close it.\\
\textrm{\textit{<ANSWER\_MODE\_RULE>}}\\
Do not output any <ref> or <bbox> blocks.\\
Escape \&, < and > in answer and target text as \&amp;, \&lt; and \&gt;.\\
Do not output Markdown fences, explanations, or text outside the required blocks.\\
After completing the answer, stop.\\[2pt]
\textbf{[Substitution for} \textrm{\textit{<ANSWER\_MODE\_RULE>}} \textbf{(G / R / GR)]}\\
$\bullet$ \textrm{\textbf{text}:} Put the concise text answer inside <answer>.\\
$\bullet$ \textrm{\textbf{number}:} Put the numeric answer with any unit requested by the question inside <answer>.\\
$\bullet$ \textrm{\textbf{unordered\_list}:} Put all answers as plain text inside <answer>, separated by commas; item order does not matter. Do not encode the answer as an array.\\
$\bullet$ \textrm{\textbf{ordered\_list}:} Put all answers as plain text inside <answer>, separated by commas in the order requested by the question. Do not encode the answer as an array.\\[2pt]
\textbf{[User Message]} \textrm{Image $I$, followed by verbatim query $q$ (with inline \texttt{<bbox>x1,y1,x2,y2</bbox>} anchors).}
}
\end{minipage}\hfill
\begin{minipage}[t]{0.49\textwidth}\kern0pt
\promptbox{Prompt S4: Benchmark Evaluation Prompt}{REGARD (Modes G \& GR)}{
\textbf{[System Message]}\\
Answer the question based on the provided image.\\
Follow the output format specified below.\\[2pt]
\relax[Output format: TAG]\\
First output exactly one nonempty <answer>...</answer> block and close it.\\
\textrm{\textit{<ANSWER\_MODE\_RULE>}}\\
Answer the question in <answer> and provide the requested regions using <ref>/<bbox> pairs.\\
Include the answer in <answer> even when the same text also appears in <ref>.\\
Then output one <ref>verbatim target text</ref><bbox>x1,y1,x2,y2</bbox> pair for each requested output target.\\
The <ref> block is required even when its text repeats the answer. Do not put <ref> or <bbox> blocks inside <answer>.\\
Each pair represents one target. Pair order does not matter. The number of answer items need not equal the number of targets.\\
Inside <bbox>, write exactly four comma-separated numbers with no square brackets or parentheses.\\
Escape \&, < and > in answer and target text as \&amp;, \&lt; and \&gt;.\\
Do not output Markdown fences, explanations, or text outside the required blocks.\\
Output boxes use original-image normalized 0\textendash 1000 xyxy coordinates: 0 <= x1 < x2 <= 1000 and 0 <= y1 < y2 <= 1000.\\
Use tight boxes for the requested targets. Output each requested target once, then stop.\\[2pt]
\textbf{[User Message]} \textrm{Image $I$, followed by verbatim query $q$ (with inline \texttt{<bbox>x1,y1,x2,y2</bbox>} anchors in GR; none in G).}
}
\end{minipage}\par\smallskip
{\footnotesize\emph{Note:} Monospace lines show the exact verbatim prompt strings; bold bracketed headers (\textbf{[...]}) and roman-italic \textit{<ANSWER\_MODE\_RULE>} denote message roles and the single answer-mode clause substituted per item.}
\end{figure*}

\paragraph{Evaluation protocol and coordinate normalization.}
Prompts~S3 and~S4 give the verbatim mode- and answer-type-conditioned evaluation prompts used across all general open-weight VLMs, post-trained variants, and proprietary API models on \bench ($\text{temperature} = 0$, \texttt{max\_tokens} $= 4{,}096$). Prior to scoring, model-specific spatial conventions---including $[y_1, x_1, y_2, x_2]$ normalized coordinates and raw image-pixel coordinates---are deterministically mapped to $[0, 1000]$ $[x_1, y_1, x_2, y_2]$ with endpoint ordering $x_1 \le x_2, y_1 \le y_2$, while specialized baselines (DOGR, GroundingPI-4B) run under their official task prompts with deterministic conversion of native region tags into $(\hat{s}_i, \hat{b}_i)$ pairs (DOGR native outputs yield $900/900$ valid answers and $0$ invalid region tags). Across all nine models in Table~\ref{tab:supp_slices_ci}, valid \texttt{<answer>} extraction reaches $99.6\%$--$100.0\%$. External benchmarks in Table~\ref{tab:external} of the main paper (DOGR-Bench~\cite{zhou2025dogr}, DocLocal4K~\cite{hu-etal-2024-mplug}, and OCRBench~v2~\cite{fu2025ocrbenchv2}) are evaluated with their official task prompts and official scoring scripts.

\section{Extended Quantitative Diagnostics}
\label{sec:supp_diagnostics}

\begin{figure*}[t]
\centering
\includegraphics[width=\textwidth]{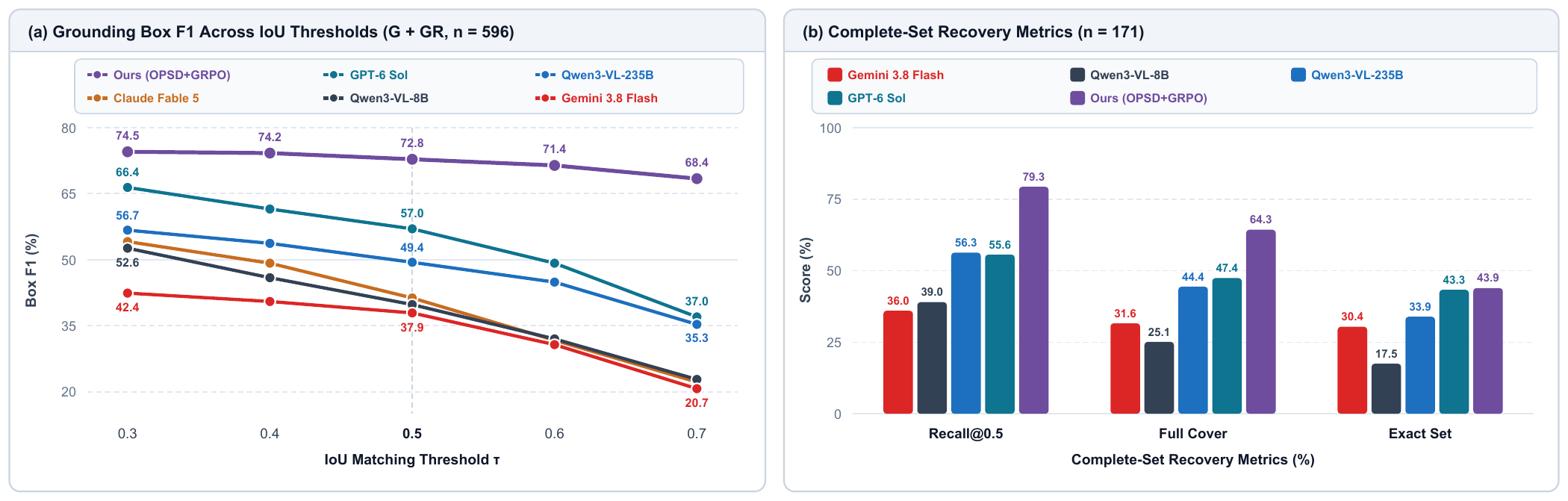}
\caption{\textbf{Localization threshold sensitivity and complete-set recovery on \bench.} \emph{(a)} Macro-averaged $\mathrm{Box}\ F_1$ across $\tau \in \{0.3, 0.4, 0.5, 0.6, 0.7\}$ on G+GR ($n = 596$). \emph{(b)} Target recall, full coverage ($\text{Recall}=1$), and exact set match on the $171$ complete-set queries.}
\label{fig:supp_sensitivity}
\end{figure*}

\paragraph{Localization precision, center-in-box check, and multi-target completeness.}
Figure~\ref{fig:supp_sensitivity} and Table~\ref{tab:supp_slices_ci} report per-item diagnostics across proprietary VLMs, Qwen3-VL backbones, and all post-trained variants including \textbf{Ours (OPSD + GRPO)}. Across $\tau \in [0.3, 0.7]$ (Figure~\ref{fig:supp_sensitivity}a), baselines reach $42.4$--$66.4$ at $\operatorname{IoU} \ge 0.3$ and drop by $21$--$32$ points at $\tau = 0.7$, whereas \textbf{Ours} stays nearly flat ($74.5 \rightarrow 72.8 \rightarrow 68.4$), exceeding every baseline's $\operatorname{IoU} \ge 0.3$ score even at $\operatorname{IoU} \ge 0.7$; center-in-box matching ($\mathrm{Pt.}\ F_1$) preserves the same ordering ($44.2$--$68.5$ on baselines vs.\ $74.4$ on \textbf{Ours}). By target count ($|T|=1$ vs.\ $|T|\ge 2$), recall drops on multi-target queries across Qwen3-VL-8B ($43.3 \rightarrow 38.3$; $35.3$ at $|T|\ge 4$), 235B ($51.7 \rightarrow 50.8$; $39.8$ at $|T|\ge 4$), GPT-6~Sol ($59.7 \rightarrow 56.4$), and Gemini~3.8~Flash ($46.0 \rightarrow 31.9$; $25.1$ at $|T|\ge 4$), whereas \textbf{Ours} lifts $|T|\ge 2$ recall to $79.0$ ($77.8$ at $|T|\ge 4$) and complete-set ($n=171$, Figure~\ref{fig:supp_sensitivity}b) coverage/exact match to $64.3\% / 43.9\%$. Among correct G/GR answers, Table~\ref{tab:supp_slices_ci} reports both zero matches at $\operatorname{IoU} \ge 0.5$ (\emph{ZH.5}, matching Section~\ref{sec:analysis}: $36.5\%$ on 8B and $24.2\%$--$59.6\%$ on other baselines vs.\ $2.9\%$ on $+~\text{GRPO}$ and $3.5\%$ on \textbf{Ours}, differing by $2/314$ items) and its strictly disjoint subset ($\max \operatorname{IoU} = 0$, \emph{ZOv}: $12.2\%$ on 8B vs.\ $1.0\%$ and $1.6\%$).

\TableSOperationDomain
\TableSSlicesAndCI

\paragraph{Operation/domain breakdowns and bootstrap intervals.}
Table~\ref{tab:supp_op_domain} reports referring ($\mathrm{Ref.}$) and grounding ($\mathrm{Box}\ F_1$, $\mathrm{Evid.}\ F_1$) breakdowns across all four ablation stages. Stage~1 $+~\text{OPSD}$ yields large referring gains on \emph{tables} ($+20.6$), \emph{documents} ($+11.9$), \emph{charts} ($+11.2$), \emph{association} ($+11.1$), and \emph{region understanding} ($+10.9$). Initializing Stage~2 from $\pi_{\mathrm{S1}}$ (\textbf{Ours}) outperforms standalone $+~\text{GRPO}$ on \emph{tables} ($70.0 \rightarrow 78.8$ $\mathrm{Ref.}$, paired bootstrap $p = 0.049$; $59.7 \rightarrow 64.9$ $\mathrm{Box}\ F_1$, $p = 0.048$), \emph{comparison} ($75.7 \rightarrow 81.4$ $\mathrm{Ref.}$), \emph{charts} ($77.4 \rightarrow 82.3$ $\mathrm{Ref.}$), and \emph{region understanding} ($88.6 \rightarrow 91.1$), lifting overall $\mathrm{Ref.}$ to $80.1$ while maintaining grounding ($72.8 / 67.5$). Across all $174$ \emph{quantification} queries (G+R+GR), answer accuracy is $43.7$ (8B), $44.8$ ($+~\text{OPSD}$), $40.8$ ($+~\text{GRPO}$), and $42.5$ (\textbf{Ours}, $74/174$, matching Section~\ref{sec:analysis} alongside $32.9 \rightarrow 71.8$ $\mathrm{Evid.}\ F_1$), while R-only quantification ($N_{\mathrm{ref}} = 26$, $3.85$ pts/item) reflects a $4$-item shift ($13/26 \rightarrow 9/26$). Image-level bootstrap $95\%$ CIs ($1{,}000$ resamples, Table~\ref{tab:supp_slices_ci}) have half-widths of ${\sim}\pm 3.1$--$3.8$ points.

\section{Qualitative Analysis and Failure Cases}
\label{sec:supp_qualitative}

\begin{figure*}[t]
\centering
\includegraphics[width=0.955\textwidth]{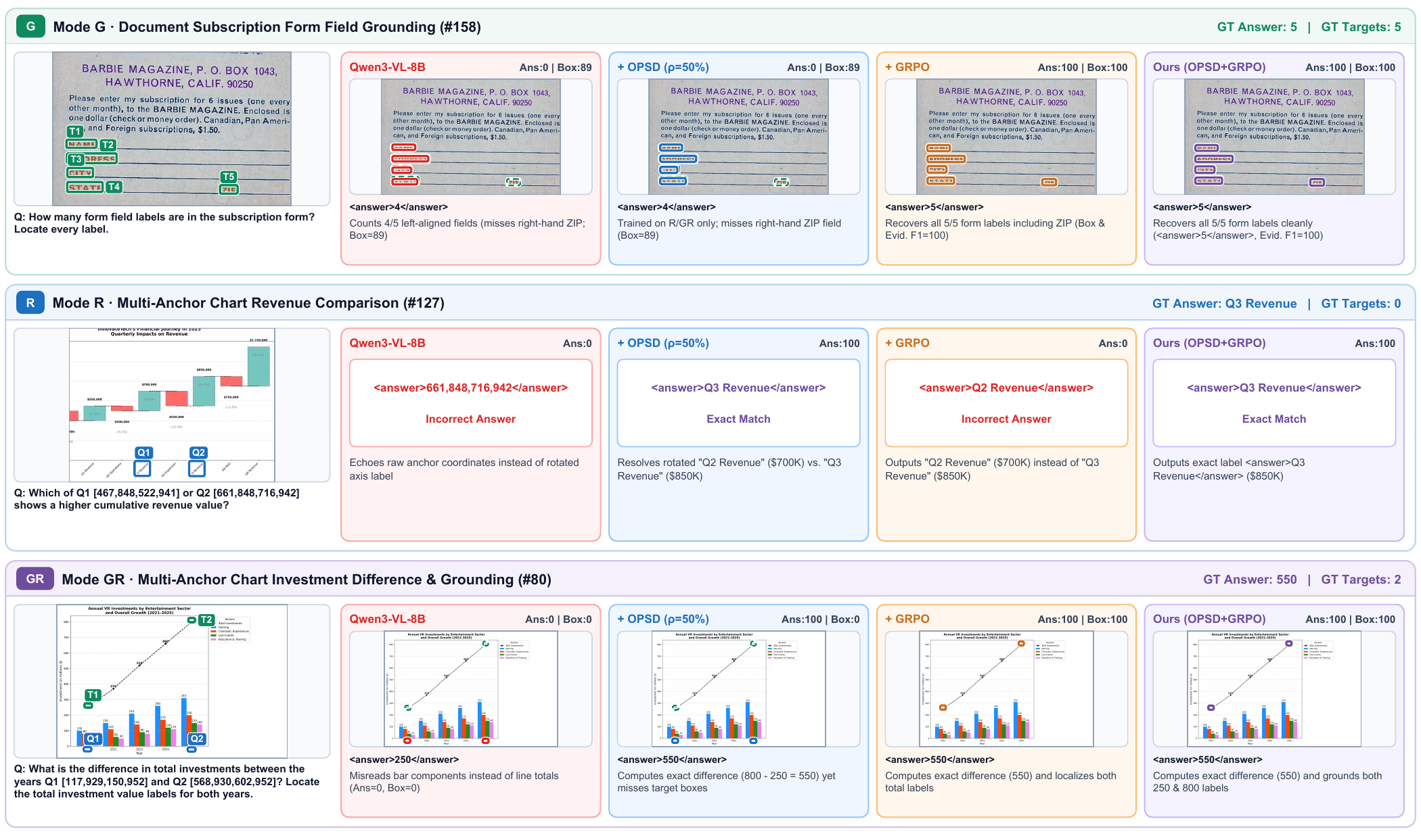}
\caption{\textbf{Ablation progression across Qwen3-VL-8B, $+~\text{OPSD}$ ($\rho = 50\%$), $+~\text{GRPO}$, and \textbf{Ours (OPSD + GRPO)} on modes G (\texttt{\#158}), R (\texttt{\#127}), and GR (\texttt{\#80}).} Left: ground-truth anchors $Q_i$ (blue) and targets $T_j$ (green); right: predicted boxes (solid) vs.\ ground truth (green dashed) with item-level $\mathrm{Ans.}$ and $\mathrm{Box}\ F_1$ scores (in \texttt{\#127}, blue tags \texttt{Q1}/\texttt{Q2} denote input anchor boxes, distinct from chart axis labels \texttt{Q2 Revenue}/\texttt{Q3 Revenue}; zoomed crops shown for readability while models observe full images).}
\label{fig:supp_qualitative}
\end{figure*}

\begin{figure*}[!t]
\centering
\includegraphics[width=0.975\textwidth]{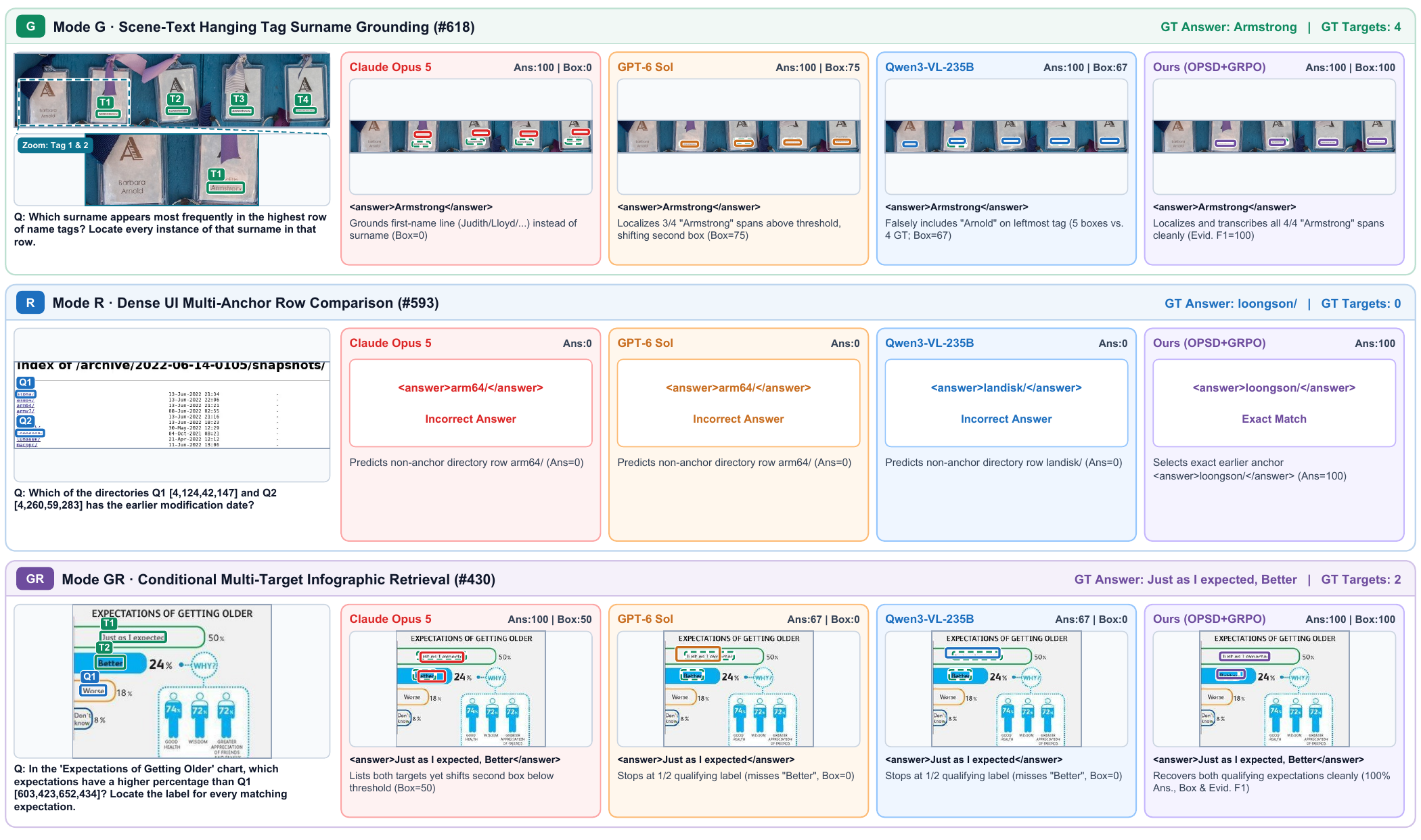}
\caption{\textbf{Qualitative comparison of \textbf{Ours (OPSD + GRPO)} against frontier proprietary and 235B VLMs} (Claude~Opus~5, GPT-6~Sol, and Qwen3-VL-235B-A22B) across modes G (\texttt{\#618}, with a zoomed inset of Tags~1--2 on the left), R (\texttt{\#593}), and GR (\texttt{\#430}).}
\label{fig:supp_frontier}
\par\bigskip
\includegraphics[width=0.975\textwidth]{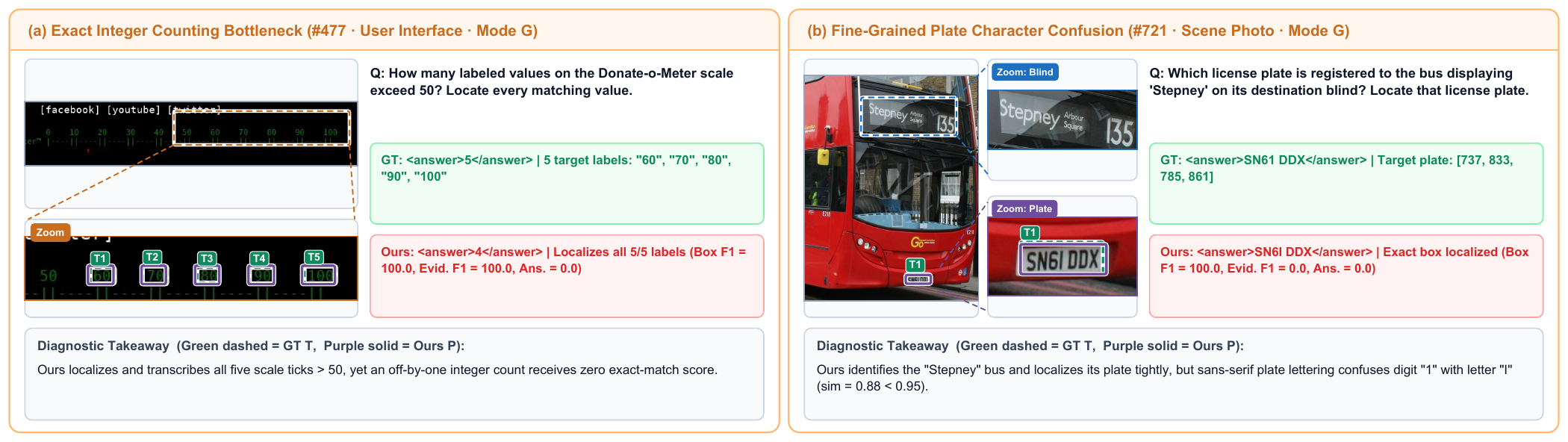}
\caption{\textbf{Representative failure cases of \textbf{Ours (OPSD + GRPO)} on \bench} (green dashed: ground-truth $T$; purple solid: predicted $P$; zoomed insets show fine-grained text regions). \emph{(a)} Off-by-one integer count despite $100\%$ target grounding (\texttt{\#477}). \emph{(b)} Single-character confusion on a bus license plate (\texttt{\#721}).}
\label{fig:supp_failures}
\end{figure*}

\paragraph{Stage-wise and frontier qualitative comparisons.}
Figure~\ref{fig:supp_qualitative} compares all four stages of our ablation progression (Qwen3-VL-8B, $+~\text{OPSD}$, $+~\text{GRPO}$, and \textbf{Ours}) across modes G, R, and GR. On subscription form grounding (\texttt{\#158}, Mode~G), Qwen3-VL-8B and $+~\text{OPSD}$ (trained only on R/GR) count only the four left-aligned field labels and miss the right-hand \texttt{ZIP} field ($\mathrm{Box}\ F_1 = 89$), whereas $+~\text{GRPO}$ and \textbf{Ours} recover all five labels ($\mathrm{Ans.} = \mathrm{Box}\ F_1 = \mathrm{Evid.}\ F_1 = 100$). On rotated chart anchors (\texttt{\#127}, Mode~R), Qwen3-VL-8B echoes raw box coordinates and standalone $+~\text{GRPO}$ outputs \texttt{Q2 Revenue} instead of \texttt{Q3 Revenue}, whereas $+~\text{OPSD}$ and \textbf{Ours} resolve \texttt{Q3 Revenue} accurately. On multi-year investment difference calculation (\texttt{\#80}, Mode~GR), $+~\text{OPSD}$ computes the exact difference ($800 - 250 = 550$) without localizing the target labels ($\mathrm{Box}\ F_1 = 0$), whereas \textbf{Ours} predicts both the exact difference and both total value boxes. Figure~\ref{fig:supp_frontier} contrasts \textbf{Ours} against Claude~Opus~5, GPT-6~Sol, and Qwen3-VL-235B: on hanging name-tag grounding (\texttt{\#618}, Mode~G), Opus~5 grounds the first-name line ($\mathrm{Box}\ F_1 = 0$), GPT-6~Sol localizes $3/4$ \texttt{Armstrong} spans ($\mathrm{Box}\ F_1 = 75$), and 235B falsely includes \texttt{Arnold} on the leftmost tag ($\mathrm{Box}\ F_1 = 67$), whereas \textbf{Ours} localizes all four \texttt{Armstrong} spans cleanly; on dense directory comparison (\texttt{\#593}, Mode~R), all three frontier baselines output non-anchor directory rows (\texttt{arm64/} or \texttt{landisk/}); and on conditional infographic retrieval (\texttt{\#430}, Mode~GR), GPT-6~Sol and 235B stop at one of two qualifying labels.

\paragraph{Failure cases.}
Figure~\ref{fig:supp_failures} shows two representative failure cases of \textbf{Ours (OPSD + GRPO)} corresponding to Section~\ref{sec:analysis} of the main paper: (a)~on \texttt{\#477}, \textbf{Ours} localizes and transcribes all five UI scale labels above $50$ ($\mathrm{Box}\ F_1 = \mathrm{Evid.}\ F_1 = 100$), yet an off-by-one integer count (\texttt{<answer>4</answer>}) yields zero exact-match score; and (b)~on \texttt{\#721}, \textbf{Ours} identifies the \emph{Stepney} bus from its top destination blind and localizes its license plate ($\mathrm{Box}\ F_1 = 100$), but confuses sans-serif digit \texttt{1} with letter \texttt{I} (\texttt{SN6I DDX} vs.\ \texttt{SN61 DDX}, edit similarity $0.88 < 0.95$).

\end{document}